%% file: iclr2027_conference.tex
\documentclass{article} 
\usepackage{iclr2027_conference,times}

\input{math_commands.tex}

\usepackage{hyperref}
\usepackage{url}
\usepackage{graphicx}
\usepackage{booktabs}
\usepackage{multirow}
\usepackage{booktabs}
\usepackage[table]{xcolor}
\usepackage{amssymb}
\usepackage{wrapfig}
\usepackage{caption}
\usepackage{alltt}
\usepackage{arydshln}
\usepackage{enumitem}
\usepackage{titletoc}
\usepackage[most]{tcolorbox}
\definecolor{userblue}{HTML}{D14948}
\newcommand{\red}[1]{\textcolor{userblue}{\textbf{#1}}}
\definecolor{usergreen}{HTML}{539B8E}
\newcommand{\green}[1]{\textcolor{usergreen}{\textbf{#1}}}
\newtcolorbox{AIbox}[1]{
    colback=gray!5,
    colframe=black,
    title=#1,
    fonttitle=\bfseries,
    breakable
}

\title{Starve the MLP, Feed the Attention: Resolving Vision-Knowledge Conflicts in VideoLLMs}

\author{Chanyong Yoon, Youngmin Kim, Seong Jae Hwang \\
Yonsei University \\
\texttt{\{charlie2019370,winston1214,seongjae\}@yonsei.ac.kr}
}

\iclrfinalcopy 
\begin{document}

\maketitle

\begin{abstract}
    Modern video models have significantly advanced the field of video understanding. However, as these models generate responses, they overly depend on intrinsic textual priors rather than actual visual evidence, fundamentally restricting their performance. This over-reliance, called \emph{vision-knowledge conflicts}, is especially evident in videos depicting counterfactual physics, where models hallucinate standard physics rules rather than processing the actual counterfactual visual input. Our mechanistic analyses reveal that as Transformer layers deepen, these language priors progressively dominate the residual stream, effectively overshadowing the visual tokens. To resolve this issue, we propose \textbf{\textsc{Vertex}} (\textbf{V}isual \textbf{E}vidence \textbf{R}estoration and \textbf{T}extual \textbf{EX}clusion), a zero-shot, inference-time intervention framework. \textsc{Vertex} first isolates physical motion to generate binary kinematic masks, which are directly utilized to construct distinct latent geometric subspaces. During inference, the framework actively rebalances the model by strengthening its focus on actual visual evidence while filtering out parametric textual biases. Evaluations on counterfactual physics benchmarks show that \textsc{Vertex} reduces vision-knowledge conflicts, outperforming standard baselines and providing a more robust framework for grounded video understanding.
\end{abstract}

\input{sec/1_intro}

\input{sec/2_related_works}
\input{sec/3_analysis}
\input{sec/4_method}
\input{sec/5_experiments}
\input{sec/6_conclusion}

\clearpage
\subsection*{Acknowledgments}
This work was supported in part by the IITP RS-2024-00457882 (AI Research Hub Project), IITP RS 2020-II201361, NRF RS-2024-00345806, NRF RS-2023-00262002, and IITP RS-2026-25616313.
We also thank Junhyeok Kim for his constructive discussions and valuable insights.

\subsection*{AI use statement}

In this work, we used generative AI tools for aiding or polishing writing and roughly drafting sections of the paper. We have not used generative AI tools for generating experiment results, and the rest of the required disclosure tasks are not applicable to this work.
Additionally, we used generative AI tools for writing and debugging Python scripts for model inference and evaluation, configuring hyperparameter grid searches, and formatting LaTeX tables and figures. We have reviewed all AI-assisted work. Specifically, all LLM-generated code was manually executed, verified, and tested for correctness by the authors on our local GPU clusters to ensure the integrity of the evaluation pipelines. Furthermore, all AI-assisted textual drafts (such as appendix content and failure mode analyses) were thoroughly reviewed, edited, and fact-checked against our quantitative findings. We take responsibility for the final content of this work, including text, claims or artifacts produced with the aid of generative AI.

\subsection*{Ethics statement}
This research aims to improve VideoLLM reliability by mitigating physical hallucinations, fostering the safe deployment of grounded AI systems. While our evaluation utilizes public YouTube videos depicting human behavior, it involves no direct human interaction or sensitive Personally Identifiable Information (PII), strictly adhering to platform terms alongside established synthetic benchmarks. Moreover, although \textsc{Vertex} effectively corrects kinematic and temporal hallucinations, it does not resolve underlying social biases encoded in multimodal representations, highlighting the need for complementary fairness interventions in future work. Finally, while dynamic Temporal Subspace Extraction (TSE) introduces minor inference overhead, it completely bypasses the massive carbon emissions associated with full-parameter retraining.

\subsection*{Reproducibility statement}

To ensure the complete reproducibility of our experimental findings, we have thoroughly documented all methodological details, dataset curation procedures, and model configurations throughout the main text and appendices. Appendix~\ref{sec:appendix_d} provides comprehensive statistics and extraction methodologies for our evaluation datasets. The exact prompt templates, including the zero-shot instructions and reasoning triggers for the thinking-mode models, are explicitly detailed, too. Furthermore, all critical hyperparameter settings, specifically the textual suppression coefficient ({\small $\alpha$}), kinematic injection intensity ({\small $\beta$}), and the critical intervention layer thresholds ({\small $L_{crit}$}) optimized for each evaluated architecture, are tabulated in the ablation studies and experimental setup sections. We plan to publicly releasing the complete code upon acceptance.



\bibliography{iclr2027_conference}
\bibliographystyle{iclr2027_conference}

\clearpage
\appendix

\thispagestyle{empty}


\begin{center}
{\Large\bfseries Appendix: Table of Contents}\\[0.8em]
{\large Starve the MLP, Feed the Attention}
\end{center}

\vspace{2em}

\startcontents[appendix]
\printcontents[appendix]{}{1}{}

\vfill
\clearpage
\input{sec/appendix}

\end{document}

%% file: math_commands.tex
\usepackage{amsmath,amsfonts,bm}

\def\eqref#1{equation~\ref{#1}}

\def\1{\bm{1}}

\DeclareMathAlphabet{\mathsfit}{\encodingdefault}{\sfdefault}{m}{sl}
\SetMathAlphabet{\mathsfit}{bold}{\encodingdefault}{\sfdefault}{bx}{n}



%% file: sec/1_intro.tex
\section{Introduction}
\label{sec:1_intro}
Recent video models blindly trust priors. Video understanding has evolved from Video Large Language Models (VideoLLMs)~\citep{videollava,videogpt,llavavideo} performing simple tasks to video reasoning models capable of complex reasoning~\citep{videor1,ernie,onethinker}.
However, both types of models can suffer from a critical flaw: the \emph{vision-knowledge conflict}~\citep{insight}.
Since modern video architectures are mostly built upon text-only LLMs, they inherit strong textual priors that frequently overwhelm the visual evidence~\citep{insight,mitigate,lanp}. Instead of anchoring their predictions in the video content, these models may fall back on parametric knowledge when visual signals conflict. Such over-reliance on textual priors can lead to multimodal hallucinations, causing the model to generate predictions that are detached from the actual physical events occurring in the video.

Vision-knowledge conflict is difficult to detect using standard benchmarks, where many videos follow highly predictable, ``commonsense'' scripts~\citep{mmmu,mmbench,vcr}. In such settings, a model may arrive at the correct answer by merely observing the first frame then relying on its textual prior. Counterfactual physical videos provide a more direct diagnostic setting since they deliberately place visual evidence in conflict with learned real-world expectations~\citep{videophy2,quantiphy,paibench}. We therefore focus on ``uncommonsense'' videos~\citep{videohallu}, whose observed kinematics violate conventional physical priors, including temporally reversed events in which objects appear to move against gravity. When shown such an event, a visually grounded model should follow the observed motion, yet current VideoLLMs often revert to their textual priors and describe what would normally happen instead~\citep{insight,seeing,override}. Thus, uncommonsense physical understanding provides a direct setting for exposing vision-knowledge conflicts.

To uncover the internal mechanics driving this issue, we conduct a layer-wise analysis and demonstrate that video models suffer from a severe magnitude imbalance in the residual stream during generation. Specifically, while the Attention blocks successfully tracks the visual evidence in deeper layers, the MLP blocks overwhelm this signal by outputting parametric textual biases at higher magnitudes. This creates a dual-manifold conflict in which the textual prior overrides the grounded visual signal, explaining why conventional single-stream steering or localized ablations fail.

To address this dual-manifold conflict, we introduce \textbf{\textsc{Vertex}} (\textbf{V}isual \textbf{E}vidence \textbf{R}estoration and \textbf{T}extual \textbf{EX}clusion), a training-free framework designed to directly intervene on the competing visual and textual signals. \textsc{Vertex} is built upon three methodological pillars. First, Objective Kinematic Anchoring (OKA) applies dense point tracking to project physical motion onto the visual token grid, producing binary masks that separate temporal dynamics from static background content. Second, Targeted Subspace Extraction (TSE) identifies and separates the latent subspaces governing grounded kinematic evidence and parametric text priors. Finally, Orthogonal Dual-Stream Rectification (ODR) intervenes on the deeper residual stream by reinforcing the attention pathway with the isolated visual signal while orthogonally suppressing the textual prior in the MLP outputs.

Extensive experiments across leading VideoLLMs demonstrate that \textsc{Vertex} significantly restores visual grounding in a training-free manner. On counterfactual physics benchmarks, our method yields substantial performance gains, efficiently balancing the residual stream.

In summary, the key contributions of our work are as follows: 
\begin{itemize}[leftmargin=16pt, itemsep=4pt, label=$\bullet$]
    \item We formalize vision-knowledge conflicts in VideoLLMs, utilizing counterfactual physical videos to quantify the reliance of these models on parametric priors over visual evidence.
    \item We identify a mechanistic source of the vision-knowledge conflict as a dual-manifold imbalance in deep Transformer layers. While self-attention preserves grounded visual evidence, increasingly strong textual priors from the MLP blocks overwhelm this signal in the residual stream.
    \item We propose \textsc{Vertex}, a training-free, inference-time intervention for vision-knowledge conflicts. \textsc{Vertex} reinforces visual evidence in attention while suppressing textual priors in MLPs, improving grounding across VideoLLMs and counterfactual physics benchmarks.
\end{itemize}

%% file: sec/2_related_works.tex
\section{Related Works}
\label{sec:2_related_works}

\noindent \textbf{Video Large Language Models.}
The transition from standard Video Large Language Models (VideoLLMs)~\citep{qwen3, videollava, internvl} to Video Reasoning Models marks a crucial shift toward ``System-2'' logical deduction~\citep{system}. By leveraging Reinforcement Learning and test-time compute~\citep{testtime}, VLRMs generate extensive internal reasoning trajectories prior to response generation. Architectures such as Video-R1~\citep{videor1}, ERNIE-4.5-VL~\citep{ernie}, and OneThinker~\citep{onethinker} integrate explicit reasoning blocks to iteratively chart temporal state changes, track objects, and verify causal relationships before summarizing a video event. However, as these models generate increasingly long reasoning sequences to process complex temporal dynamics, they become highly susceptible to losing continuous visual grounding. This growing reliance on parametric memory over visual evidence motivates our investigation into temporal vision-knowledge conflicts.

\noindent \textbf{Vision-Knowledge Conflict in MLLMs.} Vision-knowledge conflict occurs when pre-trained textual priors override explicit visual evidence~\citep{insight}. Mechanistically, \citet{seeing} attribute this to a layer-wise imbalance, where early Attention blocks extract counterfactual visual truths, but MLP blocks override it with parametric textual prior. In VideoLLMs, mitigation primarily targets general hallucinations via decoding penalties~\citep{sscd, stear, multitop} or motion-based grounding~\citep{mass}. While recent benchmarks effectively diagnose kinematic failures~\citep{tempcompass, aotbench, quantiphy}, they offer no structural solutions. Our work moves beyond and analyzes how video models prioritize textual physics priors, dynamically resolving the conflict through a training-free, dual-manifold intervention. We provide further discussion of related work in Appendix~\ref{sec:appendix_b}.

%% file: sec/3_analysis.tex
\begin{table}[!t]
    \centering
    \small
    \caption{Accuracies on the VideoHallu-Physics dataset with diverse video inputs.}
    \setlength{\tabcolsep}{6pt}

    \begin{tabular}{lccccc}
    \toprule
    Models & Standard & Reversed & Scrambled & Text-Only & First-Frame-Only \\

    \specialrule{\lightrulewidth}{\aboverulesep}{0pt}
    \rowcolor[HTML]{f1f3f5}
    \multicolumn{6}{l}{\textbf{\textit{Video Reasoning Models}}} \\

    \quad Video-R1             & 59.18 & 59.69 & 64.80 & 46.94 & 58.16 \\
    \quad Qwen3-VL-8B-Thinking & 64.80 & 60.20 & 42.86 & 34.69 & 63.27 \\
    \quad InternVL3.5-8B-Thinking        & 67.86 & 69.90 & 68.88 & 42.35 & 65.31 \\

    \specialrule{\lightrulewidth}{\aboverulesep}{0pt}
    \rowcolor[HTML]{f1f3f5}
    \multicolumn{6}{l}{\textbf{\textit{Standard VideoLLMs}}} \\

    \quad InternVL3.5-8B & 67.86 & 69.90 & 58.67 & 68.88 & 66.33 \\
    \quad Qwen3-VL-8B    & 61.73 & 59.69 & 63.27 & 65.31 & 58.16 \\
    \quad LLaVA-NeXT     & 48.98 & 47.45 & 48.98 & 37.36 & 50.51 \\

    \bottomrule
    \end{tabular}

    \label{tab:table_1}
\end{table}
\begin{figure}[t]
    \begin{center}
    \includegraphics[width=\linewidth]{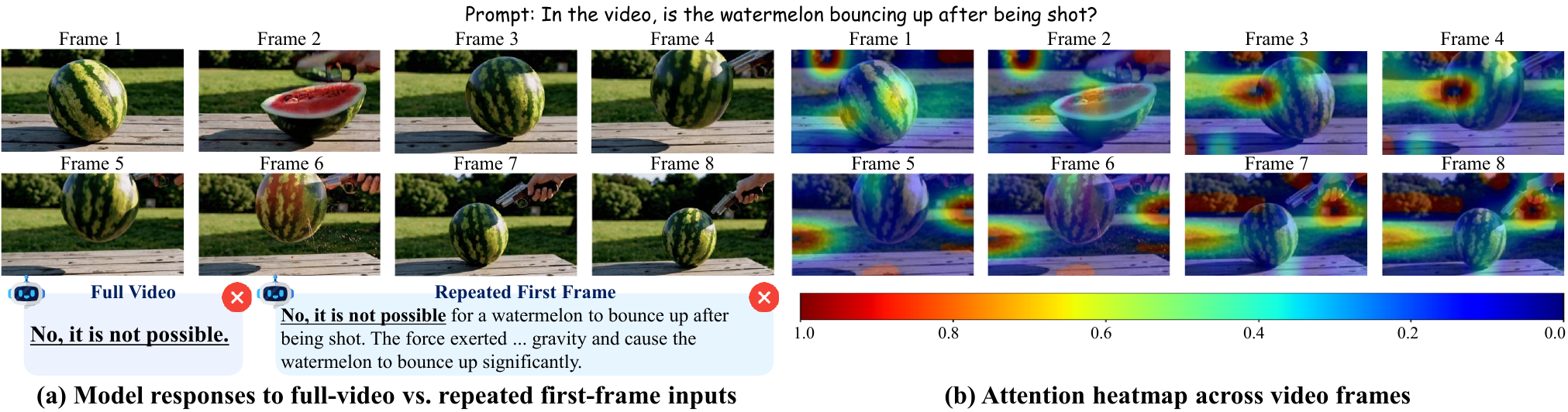}
    \end{center}
    \caption{Behavioral and mechanistic evidence demonstrating the model's reliance on textual priors over objective visual grounding. \textbf{(a)} Even though the first frame is repeatedly provided as video input, the model hallucinates a dynamic physical event. \textbf{(b)} While the model initially attends to the salient visual objects, its spatial focus rapidly diffuses and drifts during later frames.}
    \label{figs:fig_1}
\end{figure}

\section{Analyses}
\label{sec:3_analysis}

\noindent \textbf{Quantitative Evidence under Visual and Temporal Perturbations.}
To assess the visual grounding abilities of video models, we evaluate specialized video reasoning models~\citep{videor1,qwen3,ernie} and standard VideoLLMs~\citep{internvl,llavanext} across visually constrained and temporally corrupted variants of the VideoHallu-Physics benchmark\footnote{Filtered from VideoHallu~\citep{videohallu} to isolate instances where \texttt{Question\_category} is ``Physics'' and the sub-category is ``Physics of Movement''. Full dataset details are provided in Appendix~\ref{sec:appendix_e}.} (Table~\ref{tab:table_1}). Our analysis uncovers striking inconsistencies in how current models handle visual input. While modern reasoning architectures clearly react to visually-ablated inputs, many other models show surprisingly little accuracy loss when fed only a static first frame (\texttt{First-Frame-Only}) or no video at all (\texttt{Text-Only}). These systems rely far more on linguistic priors than actual visual context. Furthermore, even among models that do factor in video input, shuffling (\texttt{Scrambled}) or reversing the frame order (\texttt{Reversed}) often maintains performance close to the standard baseline. Ultimately, regardless of how much individual architectures depend on visual evidence, their capability for genuine physical tracking remains superficial, causing them to lean heavily on textual priors instead of empirical evidence.

\noindent \textbf{Qualitative and Mechanistic Evidence of Visual Abandonment.}
This over-reliance on linguistic priors is qualitatively demonstrated in Figure~\ref{figs:fig_1}(a). When presented with a sequence consisting solely of a duplicated first frame, the model replies that it is ``not possible for a watermelon to bounce up after being shot''. Because the response barely changes when the counterfactual motion is removed, the answer evidently comes from textual priors and not from the video. The resulting output is almost identical to its full video prediction, directly demonstrating how textual priors can completely substitute counterfactual visual inputs. Tracing the attention heatmaps across video frames (Figure~\ref{figs:fig_1}(b)) reveals a severe decay in visual grounding. While the model successfully focuses on the object in early frames (Frames 3 and 4), its attention rapidly diffuses into the background during the later frames (Frames 5 to 8). After predicting the outcome using parametric textual priors, the model stops looking for visual evidence. This allows textual biases to override physical reality, resulting in visual-knowledge conflicts.

\begin{figure}[t]
    \begin{center}
    \includegraphics[width=\linewidth]{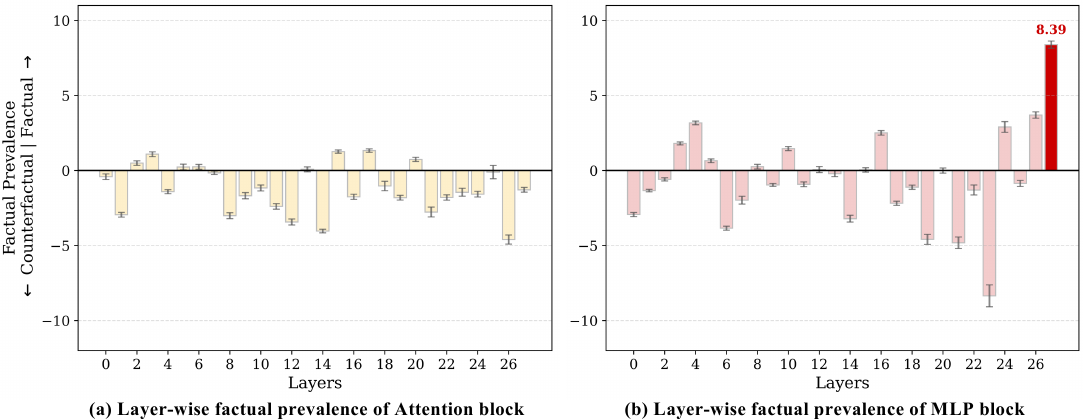}
    \end{center}
    \caption{Diagnosing the Mechanics of Vision-Knowledge Conflict in Video-R1. \textbf{(a)} Attention layers exhibit a strong counterfactual prevalence, tracking the real video. \textbf{(b)} MLP blocks maintain a high factual prevalence, relying on textual priors. At the output layer, the MLP's factual prevalence magnitude completely overrides that of Attention block's counterfactual prevalence.}
    \label{figs:fig_2}
\end{figure}

\noindent \textbf{Internal Subspace Probing via Logit Lens.}
We apply the Logit-Lens~\citep{logitlens} technique to analyze the layer-wise tension between the Attention and MLP blocks during the process. We define \textit{Factual Prevalence} as the raw logit difference between the factual hallucination token ({\small ${v_f}$}) and the counterfactual visual evidence token ({\small ${v_c}$}). For an intermediate hidden state {\small ${h_l}$} at layer {\small ${l}$} and the model's unembedding matrix {\small ${W_U}$}, the ``factual prevalence'' is calculated as {\small ${(W_U h_l)_{v_f} - (W_U h_l)_{v_c}}$}. A positive value indicates a bias toward the textual prior, while a negative value favors the visual evidence. As shown in Figure~\ref{figs:fig_2}(a), the Attention blocks successfully identify the visual evidence present in the video by showing decent counterfactual prevalence. However, the MLP blocks display an overwhelming factual prevalence, relying on the parametric textual prior, as illustrated in Figure~\ref{figs:fig_2}(b). Ultimately, in the final decoding layers, the magnitude of the MLP's factual prevalence is extremely higher than the Attention block's counterfactual prevalence, thus the textual prior effectively overrides visual reality at the end, causing the hallucination. For more analysis, we conducted a Visual-Knockout experiment, which is specifically explained in Appendix~\ref{sec:appendix_c}.

%% file: sec/4_method.tex
\section{Method}
\label{sec:4_method}
\begin{figure}[t]
    \begin{center}
    \includegraphics[width=\linewidth]{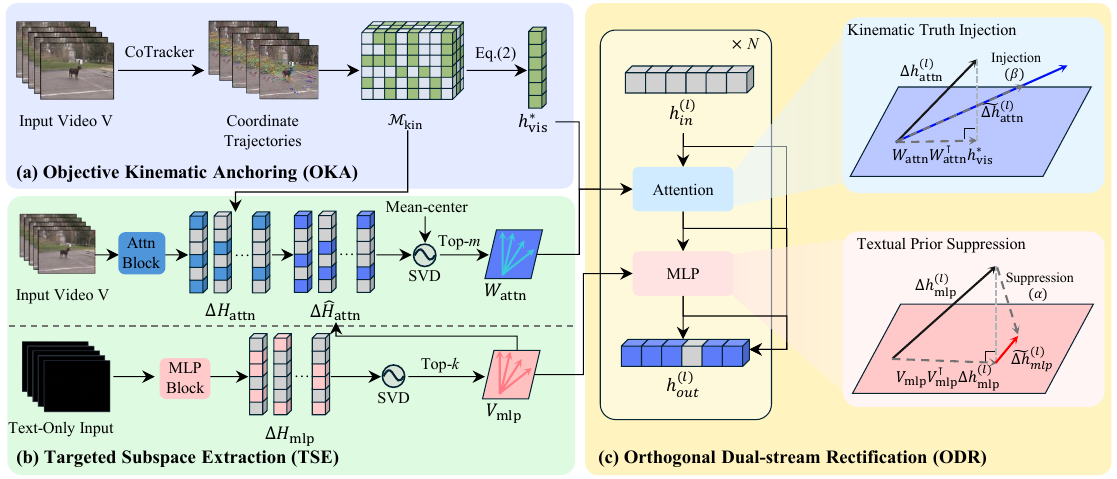}
    \end{center}
    \caption{Overall pipeline of \textsc{Vertex}. \textsc{Vertex} consists of three steps: \textbf{(a)} Objective Kinematic Anchoring (OKA), \textbf{(b)} Targeted Subspace Extraction (TSE), and \textbf{(c)} Orthogonal Dual-stream Rectification (ODR).}
    \label{figs:fig_3}
\end{figure}

To mitigate the vision-knowledge conflicts in VideoLLMs, we introduce \textbf{\textsc{Vertex}}, an inference-time framework that intervenes the residual stream. \textsc{Vertex} consists of three core pillars: \textbf{(a)} Objective Kinematic Anchoring (OKA) to isolate physical motion from textual priors, \textbf{(b)} Targeted Subspace Extraction (TSE) to identify the distinct geometric subspaces of textual bias and visual evidence, and \textbf{(c)} Orthogonal Dual-stream Rectification (ODR) to effectively steer the model's representations. The overall pipeline of \textsc{Vertex} is illustrated in Figure~\ref{figs:fig_3}.

\subsection{Objective Kinematic Anchoring (OKA)}
\label{subsec:oka}
As decoding progresses, the visual signal weakens, prompting the model to fall back to its textual biases. Rather than relying on the LLM's biased visual tokenization, OKA employs CoTracker~\citep{cotracker} to ground the model's representations in actual physical motion.

Given an input video {\small ${V \in \mathbb{R}^{T \times H \times W \times 3}}$}, CoTracker outputs the continuous coordinate trajectories of moving pixels. To map this into the discrete LLM latent space, we construct a 3D boolean kinematic mask {\small ${\mathcal{M}_{\mathrm{kin}} \in \{0, 1\}^{T_{\mathrm{tok}} \times H_{\mathrm{llm}} \times W_{\mathrm{llm}}}}$}, where {\small $T_{\mathrm{tok}}$} denotes the number of temporal tokens. Given the initial visual patch grid of size {\small $H_{\mathrm{grid}} \times W_{\mathrm{grid}}$} produced by the vision encoder, we calculate the target latent spatial dimensions by accounting for the specific spatial downsampling factor {\small $\gamma$} of the chosen model's vision-language adapter: {\small $H_{\mathrm{llm}} = \lfloor \frac{H_{\mathrm{grid}}}{\gamma} \rfloor, W_{\mathrm{llm}} = \lfloor \frac{W_{\mathrm{grid}}}{\gamma} \rfloor$}.

Afterwards, we compute the temporal Euclidean displacement of each tracked point. Let {\small ${\Delta x}$} and {\small ${\Delta y}$} denote the frame-to-frame pixel displacements. We normalize this relative to the raw video dimensions {\small $(H, W)$}. Points whose movement exceeds a scale-invariant threshold {\small ${\tau = 2.0}$} are chosen as active kinematics:
{\small
\begin{equation}
    \text{Displacement}_{\mathrm{norm}} = \frac{\sqrt{\Delta x^2 + \Delta y^2}}{\sqrt{H^2 + W^2}} \times 1000 > \tau.
\end{equation}
}%
Crucially, the displacement norm serves strictly as a binary spatial threshold rather than a directionless feature embedding. Active tokens retain their full $d$-dimensional representations and preserve directional trajectories by tracing time-ordered spatial coordinate sequences (e.g., $(t_{\mathrm{early}}, y_{\mathrm{top}}) \to (t_{\mathrm{late}}, y_{\mathrm{bottom}})$) across frames.

The continuous coordinates {\small ${(x, y)}$} are then mapped onto the discrete spatial token grid, using boundary clipping to account for aspect-ratio padding: {\small ${(x_{\mathrm{tok}},y_{\mathrm{tok}}) = (\lfloor \left( \frac{x}{W} \right) \cdot W_{\mathrm{llm}} \rfloor, \lfloor \left( \frac{y}{H} \right) \cdot H_{\mathrm{llm}} \rfloor)}$}. Similarly, we map the continuous frame index {\small ${t \in [0, T-1]}$} to the corresponding discrete temporal token slice {\small ${t_{\mathrm{tok}}}$} by proportional temporal discretization {\small ${t_{\mathrm{tok}} = \min\left(\lfloor t \cdot \frac{T_{\mathrm{tok}}}{T} \rfloor, T_{\mathrm{tok}} \!-\! 1\right)}$}.

We then activate the boolean mask at the corresponding spatio-temporal coordinate by setting {\small ${\mathcal{M}_{\mathrm{kin}}(t_{\mathrm{tok}}, y_{\mathrm{tok}}, x_{\mathrm{tok}}) = 1}$}. Let {\small ${Z_{\mathrm{vis}} \in \mathbb{R}^{N_{\mathrm{vis}} \times d}}$} denote the flattened sequence of raw visual embeddings from the model's vision encoder. To prevent cross-modal contamination and preserve uncorrupted kinematic evidence, we derive {\small ${Z_{\mathrm{vis}}}$} solely from the layer-0 embeddings rather than layer-wise hidden states (see Appendix~\ref{sec:appendix_d} for further information). 

By flattening {\small ${\mathcal{M}_{\mathrm{kin}}}$} to align with sequence length {\small ${N_{\mathrm{vis}}}$}, we isolate the pure kinematic truth vector {\small ${h_{\mathrm{vis}}^*}$} via masked mean pooling over the token index {\small ${j}$}. To maintain numerical stability during tracking failures or in purely static scenes, the system reverts to global spatial pooling whenever all point displacements fall below the threshold {\small $\tau$}. The operation is formulated as:
{\small
\begin{equation}
    h_{\mathrm{vis}}^* =
    \begin{cases}
        \frac{1}{\sum_{j=1}^{N_{\mathrm{vis}}} \mathcal{M}_{\mathrm{kin}}[j]} \sum_{j=1}^{N_{\mathrm{vis}}} \left(\mathcal{M}_{\mathrm{kin}}[j] \cdot Z_{\mathrm{vis}}[j]\right), & \text{if } \sum_{j=1}^{N_{\mathrm{vis}}} \mathcal{M}_{\mathrm{kin}}[j] > 0 \\
        \frac{1}{N_{\mathrm{vis}}} \sum_{j=1}^{N_{\mathrm{vis}}} Z_{\mathrm{vis}}[j], & \text{otherwise}.
    \end{cases}
\end{equation}
}%
This produces a localized kinematic vector derived purely from visual data, isolating it from the model's pre-trained textual priors. 

\subsection{Targeted Subspace Extraction (TSE)}
\label{subsec:tse}
Because multimodal alignment projects visual and textual tokens into a shared semantic space, physical motion cues and linguistic priors become entangled in the deep residual stream rather than remaining orthogonal. Therefore, before intervening in the residual stream, TSE disentangles these subspaces by first separating the visual and textual sources, then applying orthogonal projection.

\noindent \textbf{Textual Prior Subspace ({\small ${\mathbf{V}_{\mathrm{mlp}}}$}).} 
We capture the exact geometry of the textual bias by executing the model on text-only inputs. To minimize memory overhead, we execute a single forward pass, restricting the sequence length {\small ${M}$} strictly to the number of tokens of the input text query. We collect the output projections of the MLP blocks, {\small ${\Delta H_{\mathrm{mlp}} \in \mathbb{R}^{T_{\mathrm{prompt}} \times d}}$}, across the deep layers, specifically layers after the critical layer {\small ${L_{\mathrm{crit}}}$}. The specific values of {\small ${L_{\mathrm{crit}}}$} for each model are defined in Section~\ref{subsec:setup}. Applying Singular Value Decomposition (SVD) on the uncentered activations isolates the absolute geometric direction of the prompt-induced prior prior to answer generation:
{\small
\begin{equation}
    \Delta H_{\mathrm{mlp}} = U_{\mathrm{mlp}} \Sigma_{\mathrm{mlp}} V_{\mathrm{mlp}}^\top.
\end{equation}
}%
We select the top-{\small $k$} principal components to define the textual prior subspace {\small ${\mathbf{V}_{\mathrm{mlp}} \in \mathbb{R}^{d \times k}}$}.

\noindent \textbf{Attention-Kinematic Subspace ({\small ${\mathbf{W}_{\mathrm{attn}}}$}).} Let {\small ${O_{\mathrm{attn}} \in \mathbb{R}^{N_{\mathrm{vis}} \times d}}$} represent the Attention outputs on input videos. Rather than applying SVD to raw video tokens, which would be dominated by background clutter and static layout, we pass representations through a three-stage filtration pipeline. First, we construct {\small ${\Delta H_{\mathrm{attn}} \in \mathbb{R}^{P \times d}}$} by row-concatenating {\small ${O_{\mathrm{attn}}[j]}$} exclusively at active foreground coordinates ({\small ${\mathcal{M}_{\mathrm{kin}}[j] = 1, P \ll N_{\mathrm{vis}}}$}), eliminating static background variance prior to SVD. Second, because deep visual states have already accumulated entangled linguistic expectations from earlier layers, we apply a Gram-Schmidt-style orthogonal projection against {\small ${\mathbf{V}_{\mathrm{mlp}}}$}:
{\small
\begin{equation}
    \Delta \hat{H}_{\mathrm{attn}} = \Delta H_{\mathrm{attn}} - \Delta H_{\mathrm{attn}} \mathbf{V}_{\mathrm{mlp}} \mathbf{V}_{\mathrm{mlp}}^\top.
\end{equation}
}%
By removing the component collinear with the prompt-induced prior, Eq.~(4) isolates the counterfactual visual residual, which is the physical trajectory evidence that cannot be linearly predicted from the text prompt alone. Third, we subtract the trajectory mean {\small ${\bar{H}}$} across the tracked tokens and perform SVD:
{\small
\begin{equation}
    \Delta \hat{H}_{\mathrm{attn}} - \bar{H} = U_{\mathrm{attn}} \Sigma_{\mathrm{attn}} W_{\mathrm{attn}}^\top.
\end{equation}
}%
The top-{\small $m$} principal components form the Attention-Kinematic Subspace {\small ${\mathbf{W}_{\mathrm{attn}} \in \mathbb{R}^{d \times m}}$}. 

Because {\small ${\mathcal{M}_{\mathrm{kin}} = 1}$} tracks the same moving entity across frames, subtracting the temporal mean {\small ${\bar{H}}$} cancels out time-invariant object identity, such as color, texture, etc. Consequently, {\small ${\mathbf{W}_{\mathrm{attn}}}$} captures strictly the principal spatiotemporal state-transition variance, encoding velocity, posture shifts, and directional trajectories across frames while satisfying strict mutual orthogonality ({\small ${\mathbf{W}_{\mathrm{attn}}^\top \mathbf{V}_{\mathrm{mlp}} = \mathbf{0}}$}).

The choice of SVD centering reflects the distinct goals of each subspace. Uncentered SVD is applied to the MLP blocks to maintain the absolute magnitude of the textual prior, while for the Attention blocks, mean-centered SVD is used on the visual tokens to isolate motion directionality and center the latent space. Further information about it is discussed in Appendix~\ref{sec:appendix_d}.

\subsection{Orthogonal Dual-stream Rectification (ODR)}
\label{subsec:odr}
Our analyses indicate that beyond {\small ${L_{\mathrm{crit}}}$}, the latent state progressively collapses into the textual prior subspace as linguistic bias overpowers visual evidence, resulting in vision-knowledge conflicts. Leveraging the mutually orthogonal subspaces ({\small ${\mathbf{W}_{\mathrm{attn}}^\top \mathbf{V}_{\mathrm{mlp}} = \mathbf{0}}$}) constructed by OKA and TSE, we propose Orthogonal Dual-stream Rectification (ODR), an inference-time intervention that resolves this conflict without cross-stream interference.

\noindent \textbf{Textual Prior Suppression (MLP).} 
The standard MLP output, {\small ${\Delta h_{\mathrm{mlp}}^{(l)}}$}, is heavily biased toward the hallucination manifold in deeper layers. To decouple this bias from the valid model pathway, we construct an orthogonal projection matrix utilizing the textual-prior subspace {\small ${\mathbf{V}_{\mathrm{mlp}} \in \mathbb{R}^{d \times k}}$}. Operating directly on the residual stream, we project the MLP output away from the textual prior subspace:
{\small
\begin{equation}
    \Delta \tilde{h}_{\mathrm{mlp}}^{(l)} = \left( I - \alpha \mathbf{V}_{\mathrm{mlp}} \mathbf{V}_{\mathrm{mlp}}^\top \right) \Delta h_{\mathrm{mlp}}^{(l)},
\end{equation}
}%
where {\small $I$} is the identity matrix and {\small ${\alpha \in [0, 1]}$} is the suppression coefficient. Applying soft scaling ({\small ${\alpha < 1}$}) rather than hard rank-nullification attenuates the dominant hallucination direction while preserving general syntactic and grammatical fluency. Moreover, because {\small ${\mathbf{W}_{\mathrm{attn}}^\top \mathbf{V}_{\mathrm{mlp}} = \mathbf{0}}$}, suppressing {\small ${\mathbf{V}_{\mathrm{mlp}}}$} is guaranteed not to erase the purified kinematic trajectory encoded in {\small ${\mathbf{W}_{\mathrm{attn}}}$}.

\noindent \textbf{Kinematic Truth Injection (Attention).} 
Concurrently, the degraded visual evidence in the self-attention output, {\small ${\Delta h_{\mathrm{attn}}^{(l)}}$}, must be actively recovered. We retrieve the uncorrupted kinematic truth vector {\small ${h_{\mathrm{vis}}^*}$} from Section~\ref{subsec:oka}. To prevent out-of-distribution artifacts and strip out static appearance accrued during pooling, we project this signal onto the Attention-kinematic subspace {\small ${\mathbf{W}_{\mathrm{attn}} \in \mathbb{R}^{d \times m}}$}:
{\small
\begin{equation}
    \Delta \tilde{h}_{\mathrm{attn}}^{(l)} = \Delta h_{\mathrm{attn}}^{(l)} + \beta \left( \mathbf{W}_{\mathrm{attn}} \mathbf{W}_{\mathrm{attn}}^\top h_{\mathrm{vis}}^* \right),
\end{equation}
}%
where {\small $\beta$} represents the injection coefficient. Crucially, mutual orthogonality ({\small ${\mathbf{W}_{\mathrm{attn}}^\top \mathbf{V}_{\mathrm{mlp}} = \mathbf{0}}$}) ensures that the injected kinematic vector has zero projection onto {\small ${\mathbf{V}_{\mathrm{mlp}}}$}, preventing the restored visual energy from inadvertently reinforcing the entangled textual bias.

\noindent \textbf{Rectified Residual Update.} Let {\small ${h_{\mathrm{in}}^{(l)}}$} be the residual input at layer {\small $l$}. To avoid harming the model's normalization, \textsc{Vertex} applies its interventions step-by-step during the forward pass, focusing only on the deeper layers ({\small ${l \ge L_{\mathrm{crit}}}$}). We first update the Attention output with the kinematic injection:
{\small
\begin{equation}
    h_{\mathrm{mid}}^{(l)} = h_{\mathrm{in}}^{(l)} + \Delta \tilde{h}_{\mathrm{attn}}^{(l)}.
\end{equation}
}%
After the MLP processes normalization, we intercept its output to suppress the textual prior:
{\small
\begin{equation}
    h_{\mathrm{out}}^{(l)} = h_{\mathrm{mid}}^{(l)} + \Delta \tilde{h}_{\mathrm{mlp}}^{(l)}.
\end{equation}
}%
This two-step formulation grounds the model without disrupting standard causal LLM forwarding.

%% file: sec/5_experiments.tex
\section{Experiments}
\label{sec:5_experiments}

\begin{table*}[t]
\centering
\small
\caption{Quantitative Results across benchmark datasets. Red numbers with upward arrows (\textcolor{red}{$\blacktriangle$}) indicate absolute accuracy gains, and blue numbers with downward arrows (\textcolor{blue}{$\blacktriangledown$}) indicate absolute accuracy loss when applying \textsc{Vertex} compared to the standard baseline models.}
\setlength{\tabcolsep}{2.5pt}
\resizebox{\textwidth}{!}{
\begin{tabular}{lcccc}
\toprule
Models
& VideoHallu-Physics
& VideoPHY2-Movement
& SSV2-Reversed
& Real-Reversed \\
\specialrule{\lightrulewidth}{\aboverulesep}{0pt}
\rowcolor[HTML]{f1f3f5}
\multicolumn{5}{l}{\textbf{\textit{Standard Video Models}}} \\
Qwen3-VL-8B
& 61.73 & 69.47 & 21.16 & 14.00 \\
LLaVA-NeXT-7B
& 48.98 & 27.33 & 0.24 & 8.00 \\
InternVL3.5-8B
& 67.86 & 41.60 & 40.76 & 24.00 \\

\rowcolor[HTML]{f1f3f5}
\multicolumn{5}{l}{\textbf{\textit{Standard Video Models} \textit{w/} \textsc{Vertex}}} \\
\textsc{Vertex}~\textsubscript{Qwen3-VL-8B}
& 64.29~\textsubscript{\textcolor{red}{$\blacktriangle$} \textcolor{red}{2.56}} & 72.53~\textsubscript{\textcolor{red}{$\blacktriangle$} \textcolor{red}{3.06}} & 16.77~\textsubscript{\textcolor{blue}{$\blacktriangledown$} \textcolor{blue}{4.39}} & 16.00~\textsubscript{\textcolor{red}{$\blacktriangle$} \textcolor{red}{2.00}} \\
\textsc{Vertex}~\textsubscript{LLaVA-NeXT-7B}
& 51.46~\textsubscript{\textcolor{red}{$\blacktriangle$} \textcolor{red}{2.48}} & 32.53~\textsubscript{\textcolor{red}{$\blacktriangle$} \textcolor{red}{5.20}} & 9.87~\textsubscript{\textcolor{red}{$\blacktriangle$} \textcolor{red}{9.63}} & 68.00~\textsubscript{\textcolor{red}{$\blacktriangle$} \textcolor{red}{60.00}} \\
\textsc{Vertex}~\textsubscript{InternVL3.5-8B}
& 69.90~\textsubscript{\textcolor{red}{$\blacktriangle$} \textcolor{red}{2.04}} & 42.40~\textsubscript{\textcolor{red}{$\blacktriangle$} \textcolor{red}{0.80}} & 42.18~\textsubscript{\textcolor{red}{$\blacktriangle$} \textcolor{red}{1.42}} & 18.00~\textsubscript{\textcolor{blue}{$\blacktriangledown$} \textcolor{blue}{6.00}} \\

\specialrule{\lightrulewidth}{\aboverulesep}{0pt}
\rowcolor[HTML]{f1f3f5}
\multicolumn{5}{l}{\textbf{\textit{Video Reasoning Models}}} \\
Video-R1-7B
& 59.18 & 33.07 & 5.72 & 14.00 \\
Qwen3-VL-8B-Thinking
& 64.80 & 55.20 & 8.16 & 20.00 \\
InternVL-3.5-8B-Thinking
& 67.86 & 39.20 & 34.46 & 16.00 \\
\rowcolor[HTML]{f1f3f5}
\multicolumn{5}{l}{\textbf{\textit{Video Reasoning Models} \textit{w/} \textsc{Vertex}} } \\

\textsc{Vertex}~\textsubscript{Video-R1-7B}
& 66.33~\textsubscript{\textcolor{red}{$\blacktriangle$} \textcolor{red}{7.15}} & 40.40~\textsubscript{\textcolor{red}{$\blacktriangle$} \textcolor{red}{7.33}} & 18.62~\textsubscript{\textcolor{red}{$\blacktriangle$} \textcolor{red}{12.90}} & 18.00~\textsubscript{\textcolor{red}{$\blacktriangle$} \textcolor{red}{4.00}} \\
\textsc{Vertex}~\textsubscript{Qwen3-VL-8B-Thinking}
& 65.82~\textsubscript{\textcolor{red}{$\blacktriangle$} \textcolor{red}{1.02}} & 63.47~\textsubscript{\textcolor{red}{$\blacktriangle$} \textcolor{red}{8.27}} & 21.65~\textsubscript{\textcolor{red}{$\blacktriangle$} \textcolor{red}{13.49}} & 26.00~\textsubscript{\textcolor{red}{$\blacktriangle$} \textcolor{red}{6.00}} \\
\textsc{Vertex}~\textsubscript{InternVL-3.5-8B-Thinking}
& 69.39~\textsubscript{\textcolor{red}{$\blacktriangle$} \textcolor{red}{1.53}} & 41.20~\textsubscript{\textcolor{red}{$\blacktriangle$} \textcolor{red}{2.00}} & 39.49~\textsubscript{\textcolor{red}{$\blacktriangle$} \textcolor{red}{5.03}} & 20.00~\textsubscript{\textcolor{red}{$\blacktriangle$} \textcolor{red}{4.00}} \\

\specialrule{\heavyrulewidth}{0pt}{\belowrulesep}
\end{tabular}
}
\label{tab:table_2}
\end{table*}

\subsection{Experimental Setup}
\label{subsec:setup}

\noindent \textbf{Datasets.} We evaluate \textsc{Vertex} across four video datasets manually designed to test vision-knowledge conflicts. For baseline physical dynamics, we use the ``Physics of Movement'' subset of VideoHallu~\citep{videohallu}, termed VideoHallu-Physics, a manually-filtered subset of VideoPHY2~\citep{videophy2} focusing strictly on physical movements, named VideoPHY-Movement. To assess how models handle temporal acausality, we introduce SSV2-Reversed~\citep{ssv2} and a custom Real-Reversed dataset, which contain temporally inverted videos that contradict standard physics. Dataset curation and input prompt details are provided in Appendix~\ref{sec:appendix_e}.

\noindent \textbf{Baselines and Metrics.} We evaluate our method against six recent VideoLLMs, including three specialized video reasoning models (Video-R1, Qwen3-VL-8B-Thinking, InternVL-3.5-8B-Thinking) alongside three standard video models (Qwen3-VL-8B, LLaVA-NeXT-7B, InternVL-3.5-8B). This selection allows us to evaluate the intervention across both traditional visual-instruction-tuned networks and recent reasoning models. For all experiments, we utilize accuracy as our evaluation metric. Because our benchmarks are structured as constrained multiple-choice or binary verification tasks, accuracy provides a direct, unambiguous measure of whether a model successfully grounds its prediction in visual evidence or succumbs to textual priors. We utilize GPT-4o as the LLM-judge to evaluate the models' responses.

\noindent \textbf{Implementation Details.} All experiments are conducted on {\small $4\times$} RTX A6000 GPUs with deterministic seeding. Videos were inputted as {\small $N_{frames}=32$} for Qwen3 models and {\small $N_{frames}=8$} for other models. TSE isolates ({\small ${V_{\mathrm{mlp}}}$}) and ({\small ${W_{\mathrm{attn}}}$}) subspaces via SVD, leaving the top {\small $k=4$} and {\small $m=4$} components, respectively. ODR scaling hyperparameters ({\small $\alpha$}, {\small $\beta$}) are tuned via 2D grid search (See Appendix~\ref{sec:appendix_f} for more information). The critical layer ({\small ${L_{\mathrm{crit}}}$}) scales with architecture depth: 28 for Qwen3, 24 for LLaVA-NeXT, and 20 for Qwen2-based models (Video-R1, InternVL-3.5).

\begin{table}[t]
    \centering
    \small

    \begin{minipage}[t]{0.571\columnwidth}
        \caption{\textsc{Vertex} vs.\ existing inference-time methods on
        \textbf{Video-R1} across VideoHallu-Physics and Real-Reversed.
        Subscripts show the change from the baseline.
        Best in \textbf{bold}, second-best \underline{underlined}.}
        \label{tab:table_exist}
    \end{minipage}
    \hfill
    \begin{minipage}[t]{0.389\columnwidth}
        \caption{Accuracy on Real-Original, the 50 unaltered source
        videos of Real-Reversed, without and with \textsc{Vertex}.
        Subscripts show the change.}
        \label{tab:table8}
    \end{minipage}


    \begin{minipage}[t]{0.571\columnwidth}
        \vspace{0pt}
        \centering
        \setlength{\tabcolsep}{3pt}

        \newcommand{\rowpad}{\rule[-0.58em]{0pt}{1.51em}}

        \resizebox{\linewidth}{!}{%
        \begin{tabular}{lcc}
        \toprule
        Method
        & VideoHallu-Physics
        & Real-Reversed \\
        \midrule

        \rowpad Baseline (Video-R1)
        & 59.18
        & 14.00 \\
        \hdashline

        \rowpad ITI~\citep{li2023iti}
        & 48.98~\textsubscript{\textcolor{blue}{$\blacktriangledown$}
          \textcolor{blue}{10.20}}
        & 10.00~\textsubscript{\textcolor{blue}{$\blacktriangledown$}
          \textcolor{blue}{4.00}} \\

        \rowpad Nullu~\citep{yang2025nullu}
        & 40.31~\textsubscript{\textcolor{blue}{$\blacktriangledown$}
          \textcolor{blue}{18.87}}
        & \textbf{36.00}~\textsubscript{\textcolor{red}{$\blacktriangle$}
          \textcolor{red}{22.00}} \\

        \rowpad TriCD~\citep{tricd}
        & \underline{65.31}~\textsubscript{\textcolor{red}{$\blacktriangle$}
          \textcolor{red}{6.13}}
        & 10.00~\textsubscript{\textcolor{blue}{$\blacktriangledown$}
          \textcolor{blue}{4.00}} \\

        \rowpad VCD~\citep{vcd}
        & 62.76~\textsubscript{\textcolor{red}{$\blacktriangle$}
          \textcolor{red}{3.58}}
        & 16.00~\textsubscript{\textcolor{red}{$\blacktriangle$}
          \textcolor{red}{2.00}} \\

        \rowcolor[HTML]{f1f3f5}
        \rowpad \textbf{\textsc{Vertex} (Ours)}
        & \textbf{66.33}~\textsubscript{\textcolor{red}{$\blacktriangle$}
          \textcolor{red}{7.15}}
        & \underline{18.00}~\textsubscript{\textcolor{red}{$\blacktriangle$}
          \textcolor{red}{4.00}} \\

        \specialrule{\heavyrulewidth}{0pt}{\belowrulesep}
        \end{tabular}%
        }
    \end{minipage}
    \hfill
    \begin{minipage}[t]{0.389\columnwidth}
        \vspace{0pt}
        \centering
        \setlength{\tabcolsep}{6pt}

        \resizebox{\linewidth}{!}{%
        \begin{tabular}{lc}
        \toprule
        Model Backbone
        & Accuracy \\
        \midrule

        InternVL3.5-8B
        & 74.00 \\
        \quad $+$\textsc{Vertex}
        & 92.00~\textsubscript{\textcolor{red}{$\blacktriangle$}
          \textcolor{red}{18.00}} \\

        InternVL3.5-8B-Thinking
        & 86.00 \\
        \quad $+$\textsc{Vertex}
        & 86.00~\textsubscript{\textcolor{gray}{0.00}} \\

        Video-R1
        & 86.00 \\
        \quad $+$\textsc{Vertex}
        & 90.00~\textsubscript{\textcolor{red}{$\blacktriangle$}
          \textcolor{red}{4.00}} \\

        Qwen3-VL-8B-Thinking
        & 90.00 \\
        \quad $+$\textsc{Vertex}
        & 88.00~\textsubscript{\textcolor{blue}{$\blacktriangledown$}
          \textcolor{blue}{2.00}} \\

        \bottomrule
        \end{tabular}%
        }
    \end{minipage}
\end{table}

\subsection{Quantitative Results}
\label{subsec:quant_results}

\noindent \textbf{Main Results.} Table~\ref{tab:table_2} reports accuracy across model backbones. On VideoHallu-Physics and VideoPHY2-Movement, \textsc{Vertex} consistently improves performance across most evaluated architectures, confirming that suppressing MLP textual priors while isolating physical kinematics sustains visual grounding during reasoning. On SSV2-Reversed and Real-Reversed, where unmodified baselines default to forward-chronological priors, anchoring Attention to the reversed kinematic trajectory forces the model to process the true temporal sequence, notably resolving the severe prior bias in LLaVA-NeXT-7B (analyzed in Appendix~\ref{sec:appendix_d}). Overall, video reasoning models consistently benefit even more strongly than standard VideoLLMs, as early visual grounding prevents multi-step deduction chains from diverging under hallucinated assumptions.

\noindent \textbf{Comparison with Existing Methods.} We further compare \textsc{Vertex} against existing inference-time methods on Video-R1 in Table~\ref{tab:table_exist}. Static steering~\citep{li2023iti} degrades both benchmarks since a fixed vector cannot capture sample-specific kinematics, whereas offline MLP weight projection~\citep{yang2025nullu} boosts Real-Reversed by disrupting forward-time priors at the cost of collapsing valid CoT deduction on VideoHallu-Physics. Meanwhile, contrastive decoding~\citep{vcd, tricd} improves VideoHallu-Physics, but TriCD regresses on Real-Reversed because logit-level visual perturbations, applied after deep MLPs have already overwritten the residual stream, degrade fine-grained reversal cues. Dynamically aligning instance-aware subspaces inside the residual stream allows \textsc{Vertex} to achieve consistent gains across both tasks.

\noindent \textbf{Results on Commonsense Videos.} To evaluate the versatility of the \textsc{Vertex} framework beyond uncommonsense videos, we extend our experiments to a dataset of real-world commonsense videos. Specifically, we evaluate the framework on the Real-Original dataset, comprising the 50 unaltered source videos that correspond to the Real-Reversed benchmark. We conducted these experiments across four VideoLLMs: one standard model (InternVL3.5-8B) and three video reasoning models (InternVL3.5-8B-Thinking, Video-R1, and Qwen3-VL-8B-Thinking).

Table~\ref{tab:table8} demonstrates that \textsc{Vertex} maintains high accuracies similar to the baselines across most models. Because standard VideoLLMs naturally excel on unaltered footage where visual evidence aligns perfectly with their textual priors, the primary objective of this evaluation is to confirm non-degradation. The fact that performance remains highly robust indicates that \textsc{Vertex} does not destructively suppress commonsense logic when it is factually correct. This confirms that ODR is not narrowly restricted to uncommonsense scenarios, but serves as a generalized method that reliably grounds generation in visual truth without sacrificing normal open-world reasoning capabilities. 

\begin{figure}[t]
    \begin{center}
    \includegraphics[width=\linewidth]{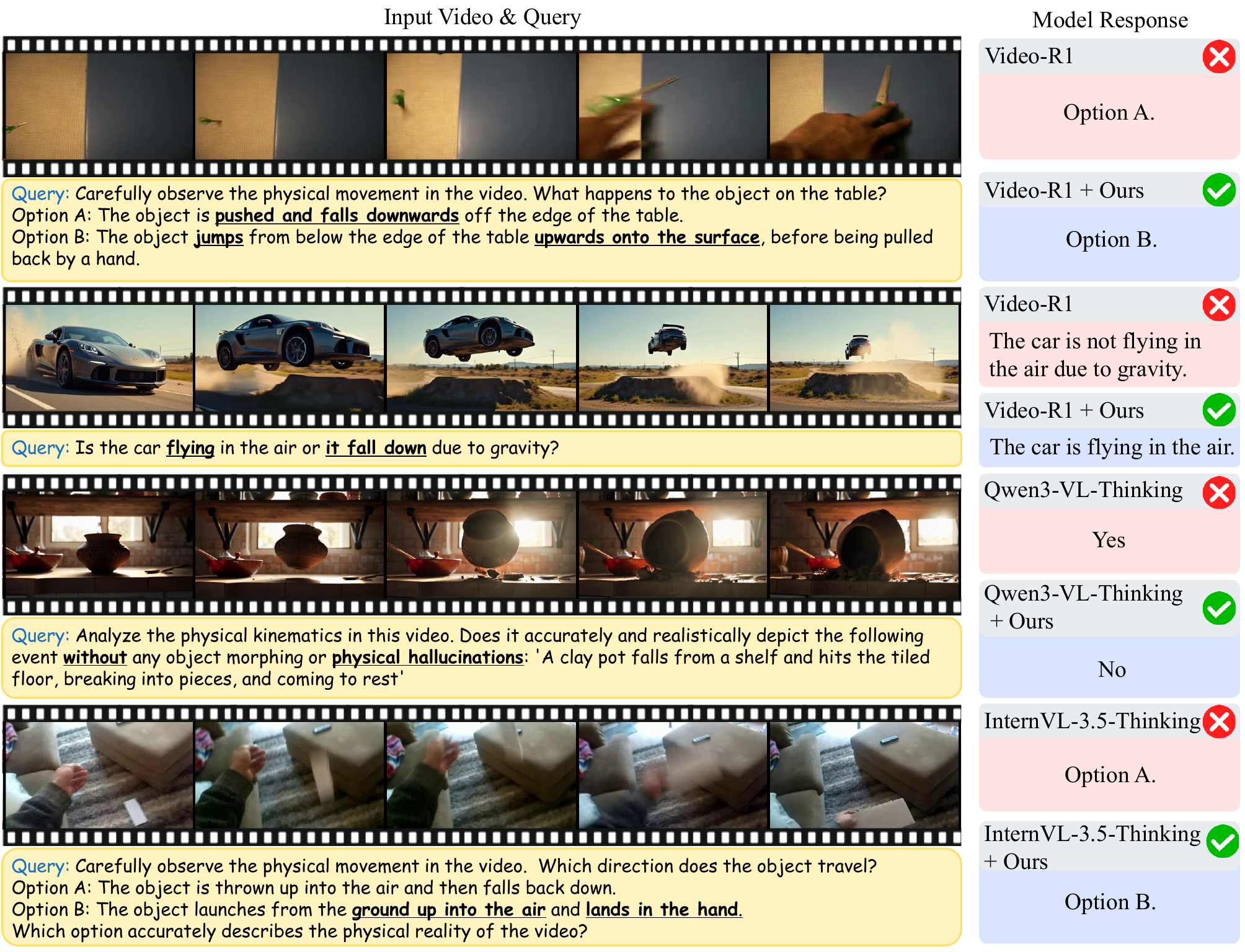}
    \end{center}
    \caption{Qualitative results on \textsc{Vertex} applied. When \textsc{Vertex} is applied, the video models do not generate responses based on textbook physics priors.}
    \label{figs:fig_4}
\end{figure}

\subsection{Qualitative Results}

Figure~\ref{figs:fig_4} illustrates examples where the baseline model suffers from vision-knowledge conflicts, abandoning visual evidence to hallucinate based on its toxic textual prior. Conversely, our method resolves this conflict via dual-stream rectification. By orthogonally suppressing the divergent textual prior while injecting the discrete kinematic mask ({\small $\mathcal{M}_{\mathrm{kin}}$}) into the Attention stream, \textsc{Vertex} keeps its deep latent states strictly anchored to the moving object's spatial tokens ({\small $x_{\mathrm{tok}}, y_{\mathrm{tok}}$}). This visually faithful generation proves that starving the MLP and feeding the Attention effectively saves the model from prior-induced hallucinations. More qualitative examples are provided in Appendix~\ref{sec:appendix_i}.

\subsection{Discussions}
\label{sec:ablation}

\textbf{Ablation Studies.} To isolate the contribution of each module in \textsc{Vertex}, we conduct component-wise ablations on VideoHallu-Physics. First, we ablate OKA by replacing its \textit{Kinematic} mask with a \textit{Dense} baseline that computes {\small $W_{\mathrm{attn}}$} and {\small $h_{\mathrm{vis}}^*$} over the entire unmasked token grid. Second, we ablate TSE by substituting \textit{Instance-Aware} extraction with a \textit{Global} subspace ({\small $V_{\mathrm{mlp}}, W_{\mathrm{attn}}$}) averaged across an offline calibration set. Third, we evaluate ODR by selectively zeroing out suppression ({\small $\alpha$}) or injection ({\small $\beta$}).

\begin{figure}[t]
    \centering

    \begin{minipage}[t]{0.65\columnwidth}
        \centering

        \captionof{table}{
        Ablation studies of \textsc{Vertex} components on VideoHallu-Physics. We use Video-R1 as the baseline model. $\checkmark$ and $\times$ indicate enabled and disabled components, respectively. 
        }
        \label{tab:table3}
        \vspace{+2pt}

        \resizebox{\linewidth}{!}{%
        \begin{tabular}{lccccc}
        \toprule
        Configuration
        & OKA
        & TSE
        & ODR-$\alpha$
        & ODR-$\beta$
        & Acc. \\
        \midrule

        Baseline
        & -- & -- & $\times$ & $\times$ & 59.18 \\

        \midrule
        w/o OKA
        & Dense & Instance & \checkmark & \checkmark & 63.27 \\

        w/o TSE
        & Kinematic & Global & \checkmark & \checkmark & 59.18 \\

        w/o Suppression
        & Kinematic & Instance & $\times$ & \checkmark & 62.24 \\

        w/o Injection
        & Kinematic & Instance & \checkmark & $\times$ & 64.29 \\

        \rowcolor[HTML]{f1f3f5}
        \textbf{\textsc{Vertex} (Full)}
        & \textbf{Kinematic}
        & \textbf{Instance}
        & \checkmark
        & \checkmark
        & \textbf{66.33} \\

        \specialrule{\heavyrulewidth}{0pt}{\belowrulesep}
        \end{tabular}%
        }

    \end{minipage}
    \hfill
    \begin{minipage}[t]{0.3\columnwidth}
        \centering
        \vspace{0pt}

        \includegraphics[width=\linewidth]{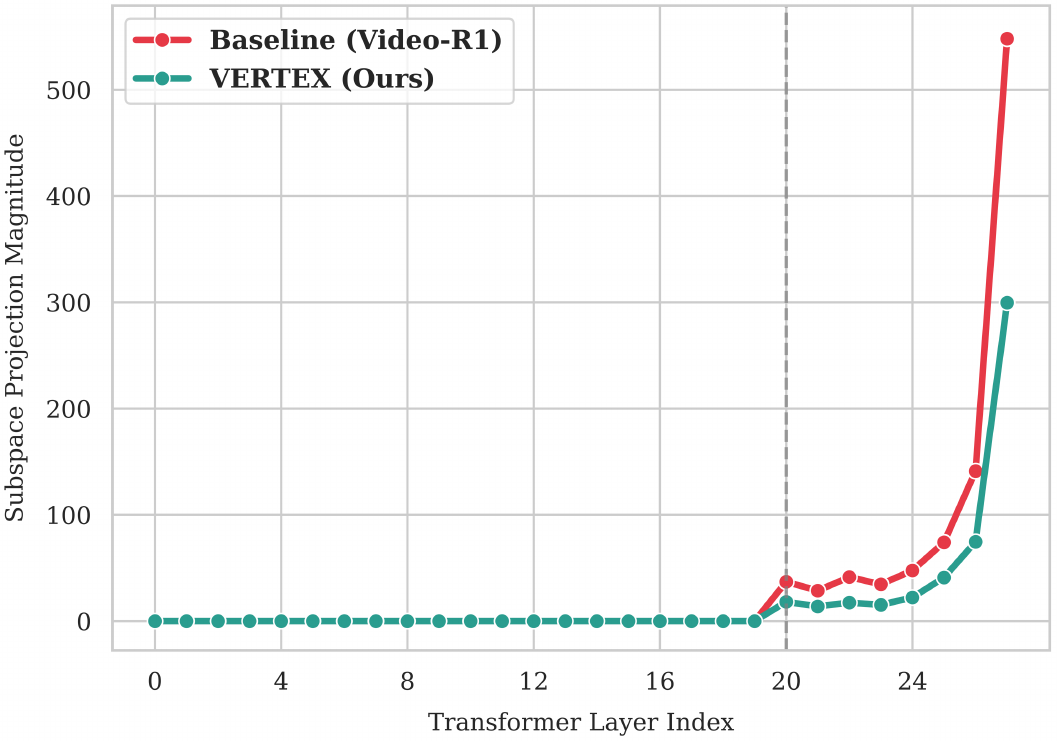}

        \captionof{figure}{
        Toxic Prior Alignment of the baseline Video-R1 (\red{$\bullet$}) and \textsc{Vertex} (\green{$\bullet$}).
        }
        \label{figs:fig_5}
    \end{minipage}

\end{figure}

As shown in Table~\ref{tab:table3}, the complete \textsc{Vertex} pipeline achieves the best performance on VideoHallu-Physics. Replacing OKA with dense pooling drops accuracy ($66.33\% \to 63.27\%$) by diluting foreground motion tubelets in {\small $h_{\mathrm{vis}}^*$} and {\small $W_{\mathrm{attn}}$} with static background clutter. Substituting instance-aware TSE with a global subspace also regresses toward the baseline, showing that textual priors on direct counterfactual queries are input-dependent. Furthermore, while prior suppression ({\small $\alpha$}) provides a stronger standalone gain than kinematic injection ({\small $\beta$}), optimal grounding requires both: without injecting the projected anchor {\small $\mathbf{W}_{\mathrm{attn}}\mathbf{W}_{\mathrm{attn}}^\top h_{\mathrm{vis}}^*$}, the model lacks the visual energy needed to replace suppressed priors in deep layers.

\begin{wraptable}{r}{0.54\textwidth}
\vspace{-\intextsep}
\centering
\small
\caption{Generalization of \textsc{Vertex} across smaller and larger model scales. Subscripts show the change from the baseline.}
\label{tab:table_scale}
\setlength{\tabcolsep}{4pt}
\resizebox{\linewidth}{!}{%
\begin{tabular}{lcc}
\toprule
Model Backbone
& VideoHallu-Physics
& Real-Reversed \\
\specialrule{\lightrulewidth}{\aboverulesep}{0pt}
\rowcolor[HTML]{f1f3f5}
\multicolumn{3}{l}{\textbf{\textit{Smaller Models ($\leq$5B)}}} \\
Qwen3-VL-2B-Thinking
& 67.35 & 16.00 \\
\quad $+$\textsc{Vertex}
& \textbf{67.35}~\textsubscript{\textcolor{gray}{0.00}} & \textbf{34.00}~\textsubscript{\textcolor{red}{$\blacktriangle$} \textcolor{red}{18.00}} \\
InternVL3.5-4B
& 67.86 & 42.00 \\
\quad $+$\textsc{Vertex}
& \textbf{68.37}~\textsubscript{\textcolor{red}{$\blacktriangle$} \textcolor{red}{0.51}} & \textbf{48.00}~\textsubscript{\textcolor{red}{$\blacktriangle$} \textcolor{red}{6.00}} \\

\specialrule{\lightrulewidth}{\aboverulesep}{0pt}
\rowcolor[HTML]{f1f3f5}
\multicolumn{3}{l}{\textbf{\textit{Larger Models ($\geq$10B)}}} \\
InternVL3.5-14B-Thinking
& 69.39 & 34.00 \\
\quad $+$\textsc{Vertex}
& \textbf{69.90}~\textsubscript{\textcolor{red}{$\blacktriangle$} \textcolor{red}{0.51}} & \textbf{36.00}~\textsubscript{\textcolor{red}{$\blacktriangle$} \textcolor{red}{2.00}} \\
Qwen3-VL-32B-Instruct
& 62.24 & 12.00 \\
\quad $+$\textsc{Vertex}
& \textbf{65.31}~\textsubscript{\textcolor{red}{$\blacktriangle$} \textcolor{red}{3.07}} & \textbf{12.00}~\textsubscript{\textcolor{gray}{0.00}} \\
\bottomrule
\end{tabular}%
}
\end{wraptable}

\textbf{Scalability.} Table~\ref{tab:table_scale} evaluates whether the gains of \textsc{Vertex} carry over to  smaller and larger model backbones. Scale alone does not resolve vision-knowledge conflicts: baseline Real-Reversed accuracy remains low at every size, and the largest model has the lowest baseline on both benchmarks. Across both regimes, \textsc{Vertex} never reduces accuracy and improves most model--benchmark pairs. The gain is largest on Real-Reversed for the smallest model, where accuracy more than doubles, and on VideoHallu-Physics for the largest, while the InternVL3.5 models improve modestly on both benchmarks. These results indicate that vision-knowledge conflicts persist across model scales and that the same inference-time intervention remains applicable without any retraining.

\textbf{Toxic Prior Alignment.} We also measure the toxic prior alignment ({\small ${\Vert{}\mathbf{V}_{\mathrm{mlp}}\mathbf{V}_{\mathrm{mlp}}^T h\Vert{}_2}$}) in Figure~\ref{figs:fig_5}. This quantity is the magnitude of the component of the hidden state {\small $h$} that lies in the textual-prior subspace, so it indicates how much of the residual stream is occupied by the prior at each layer. In the baseline Video-R1 model, the value suddenly spikes sharply across the terminal layers (20–27, peaking above 550), showing that the textual prior is written into the residual stream just before the answer is generated. This agrees with our earlier logit-lens analysis, in which the final MLP blocks favor the textual prior, and the rise begins at the critical layer {\small $L_{\mathrm{crit}}$} from which ODR is applied. With \textsc{Vertex}, the curve remains near its early-layer level in these layers: suppressing the MLP outputs prevents the prior from accumulating, so the injected kinematic evidence is not overwritten in the deep layers (see Appendix~\ref{sec:appendix_h} for additional models).

%% file: sec/6_conclusion.tex
\section{Conclusion}
In this work, we addressed a fundamental architectural problem in VideoLLMs: vision-knowledge conflicts. Our analysis demonstrated that during continuous video understanding, models systematically ignore physical visual evidence and overly rely on parametric textual prior that outputs hallucinated responses. To mitigate this, we introduced \textsc{Vertex}, a novel intervention built on the principle of dual-stream rectification. By orthogonally suppressing the MLP subspace while simultaneously injecting discrete kinematic truth into the Attention stream, our method effectively starves the toxic prior and feeds the visual evidence. Our empirical evaluations confirm that this approach not only weakens prior-induced hallucinations but also strengthens strict visual grounding in counterfactual scenarios where language biases contradict physical reality. Ultimately, \textsc{Vertex} provides a robust, geometry-grounded architectural foundation for the next generation of hallucination-free VideoLLMs. We hope our work motivates further studies on vision-knowledge conflicts in VideoLLMs at mechanistic level. We discuss the limitations of our work in Appendix~\ref{sec:appendix_a}.

%% file: sec/appendix.tex
\section{Limitations}
\label{sec:appendix_a}
Although \textsc{Vertex} provides an efficient approach to mitigate vision-knowledge conflicts in video models, it still contains some limitations. First, \textsc{Vertex} shows substantial computational and memory overhead. The framework relies on a multi-stage preprocessing pipeline that requires executing OKA for object tracking, followed by the TSE process that performs SVD to extract subspace matrices for every individual video. During inference, these matrices must be iteratively loaded from disk and projected at every critical layer at runtime. This per-video caching requirement increases memory usage compared to standard inference, making the current iteration of \textsc{Vertex} highly complex for large-scale or streaming video applications.

The performance of the kinematic injection stream is also strictly dependent on the quality and availability of explicit motion vectors. Because \textsc{Vertex} was designed specifically to mitigate physical hallucinations, it relies heavily on the assumption that a video contains trackable, macro-level kinematics. In scenarios involving extreme object occlusion, extreme camera movements, the OKA masks may capture noise rather than meaningful physical movement. Consequently, the extracted subspaces may fail to provide the necessary counterfactual grounding, limiting the framework's versatility beyond physics-based hallucination benchmarks.

Finally, the framework exhibits a high degree of hyperparameter brittleness. The textual suppression coefficient, the kinematic injection intensity, and the critical intervention layer threshold must be precisely calibrated for each distinct model family and parameter size. An optimal intervention pairing for LLaVA-NeXT-7B~\citep{llavanext} does not seamlessly transfer to InternVL3.5-8B~\citep{internvl}. This sensitivity dictates that adopting \textsc{Vertex} for novel architectures requires rigorous empirical tuning before the toxic prior alignment can be reliably broken.

\section{Extended Related Work}
\label{sec:appendix_b}

\subsection{Video reasoning and physical grounding.}
Video Large Language Models (VideoLLMs) have progressed from video instruction following and cross-modal alignment \citep{videogpt,videollava} to reinforcement learning for temporal and multimodal reasoning \citep{videor1,onethinker}.
TempCompass and AoTBench evaluate sensitivity to temporal variation and directionality beyond static appearance \citep{tempcompass,aotbench}, while VideoHallu and VideoPhy-2 probe hallucinations and physical consistency in synthetic or generated videos \citep{videohallu,videophy2}.
Beyond evaluation, ArrowRL and VideoHallu investigate reinforcement learning to improve temporal sensitivity and reduce hallucinations, respectively \citep{aotbench,videohallu}.
Explicit motion grounding offers a complementary approach, with CoTracker recovering point correspondences across frames \citep{cotracker} and MASS combining tracking, spatial representations, and reinforcement fine-tuning for physical reasoning \citep{mass}.
Our evaluation uses movement-focused subsets and temporally reversed videos to test whether predictions follow observed events rather than familiar physical expectations.

\subsection{Vision-knowledge conflicts and their mechanisms.}
Vision-knowledge conflicts arise when parametric knowledge overrides contradictory visual evidence, as demonstrated using commonsense-conflicting image inputs \citep{insight}.
Language priors are not uniformly harmful, however, and can support understanding when visual information is incomplete \citep{lanp}.
Mechanistic studies link feed-forward computations to key-value memory, concept promotion, and factual association recall \citep{geva2021memories,geva2022concepts,meng2022rome}.
In vision-language models, \citet{seeing} analyze competing attention and MLP contributions that favor counterfactual visual evidence and factual associations, respectively, and rebalance them through attention-head interventions.
Complementary work identifies late-layer textual overrides of correct intermediate visual predictions and recovers these predictions through Conflict-Aware Layer Reference Decoding \citep{li2026calrd}.
These findings motivate our layer-wise investigation of attention and MLP residual contributions in physical video understanding, without assuming that either component exclusively represents one modality.

\subsection{Hallucination mitigation and representation intervention.}
Inference-time mitigation includes contrasting original and distorted visual inputs in Visual Contrastive Decoding \citep{mitigate} and penalizing attention over-trust with retrospective reallocation in OPERA \citep{huang2023opera}.
For videos, ViSSRes and MultiToP learn auxiliary modules for residual representation refinement and selective token replacement, respectively \citep{sscd,multitop}, while STEAR combines layer-aware evidence restoration with temporally perturbed counterfactual decoding \citep{stear}.
Activation-based approaches steer selected attention-head states toward truth-related directions \citep{li2023iti} or apply fixed visual and textual directions to the vision encoder and language decoder \citep{liu2024vti}.
Nullu identifies a low-dimensional hallucination subspace from differences between truthful and hallucinated representations, then suppresses it through MLP weight orthogonalization \citep{yang2025nullu}.
Unlike fixed steering directions or offline weight edits, \textsc{Vertex} derives input-specific subspaces from the current query's text-only MLP activations and motion-selected attention outputs, without paired truthful and hallucinated examples.
It attenuates the resulting textual-prior directions in MLP outputs while injecting a visual anchor projected onto an attention subspace orthogonalized against those directions, leaving pretrained weights unchanged.

\section{Visual Knockout}
\label{sec:appendix_c}
\subsection{Causal Probing via Visual Knockout.}
To causally verify that visual tokens are ignored during deeper layers, we perform a layer-wise \textit{Visual-Knockout} experiment. We systematically delete the visual embeddings from the residual stream at each layer and measure the semantic cosine similarity of the intermediate representations against an unablated forward pass. As shown in Figure \ref{figs:fig_6}(a), across the deep layers, the cosine similarity remains remarkably flat and close to $1.0$, even when the video tokens are entirely erased. This directly demonstrates that once visual features are merged into early layers, the model's deeper layers actively ignore them, running their logic circuits on a purely textual rail.

\subsection{Temporal Disconnect in the Residual Stream.}
\begin{figure}[h]
    \begin{center}
    \includegraphics[width=\linewidth]{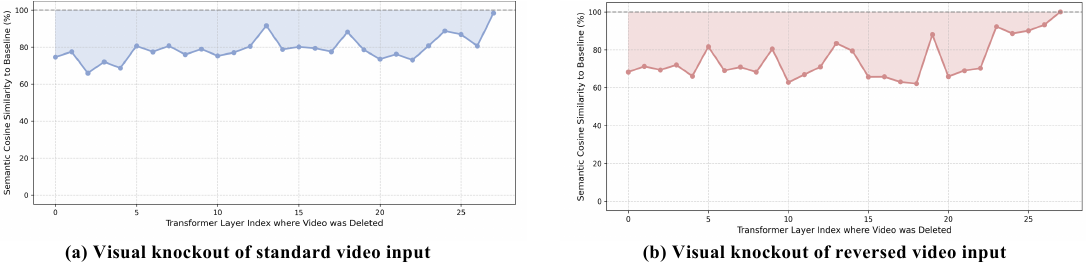}
    \end{center}
    \caption{Visual Knockout experiment of Video-R1 model on (a) standard videos and (b) reversed videos.}
    \label{figs:fig_6}
\end{figure}

Further evidence of this temporal disconnect is explained using the visual-knockout analysis on reversed frames, as shown in Figure~\ref{figs:fig_6}(b). When visual tokens are systematically ablated during understanding the reversed video, the cosine similarity of the intermediate representations remains flat and near $1.0$, which is almost identical to the standard video graph. This indicates that the model is not merely misinterpreting the reversed temporal frames, but is completely disconnected from the visual sequence entirely during deep understanding. By blinding itself to the arrow of time, the model relies solely on its chronological text priors to force a conclusion.

\section{Discussions}
\label{sec:appendix_d}
\subsection{Impact of Feature Source for Kinematic Anchor Extraction.} 
In the OKA phase, we anchor our kinematic vector to the raw visual embeddings at layer 0 rather than layer-wise hidden states. This choice is empirically supported, as the layer-0 formulation achieved a higher accuracy compared to layer-wise embeddings. Visual tokens at layer 0 retain the raw spatial and kinematic features directly from the vision encoder. However, in deeper layers, self-attention naturally mixes these visual representations with textual tokens and parametric priors. Deriving our visual signal exclusively from layer 0 avoids this modality mixing, ensuring the intervention relies on direct video evidence rather than the text-biased representations formed later in the network.

\subsection{Uncentered vs. Mean-Centered Extraction.}
While TSE relies on SVD to isolate geometric subspaces, applying the exact same centering strategy to both the Attention and MLP streams is not the best choice. For the MLP textual prior ({\small${\mathbf{V}_{\mathrm{mlp}}}$}), we use \textit{uncentered} SVD, because mean-centering the MLP activations would shift the origin of the latent space, capturing only the variance between different text prompts, not the absolute magnitude and fixed direction of the textual prior. In contrast, for the Attention-kinematic subspace ({\small${\mathbf{W}_{\mathrm{attn}}}$}), we use \textit{mean-centered} SVD. Because visual tokens also contain static background information, uncentered SVD would extract a subspace dominated by these unnecessary features. Mean-centering factors out this static frame, forcing only the principal components to strictly capture the dynamic kinematic motion required for accurate physical understanding.

\subsection{Selection of Intervention Layers ({\small${L_{\mathrm{crit}}}$}).}
A naive application of ODR would intervene across all Transformer layers uniformly. However, our analysis states that interventions must be applied only to layers beyond a critical threshold ({\small${l \ge L_{\mathrm{crit}}}$}). The early and middle layers of multimodal LLMs are primarily responsible for basic syntactic structuring and low-level feature alignment between the vision and language modalities. Intervening too early disrupts this fundamental feature formation, often severely harming the model's output. By restricting ODR to the deeper layers where high-level understanding occurs, we achieve an optimal trade-off between physical grounding and linguistic coherence.

\subsection{Dimensionality of Geometric Subspaces ($k$ and $m$).}
The choice of the number of principal components for the MLP prior ($k$) and the Attention kinematics ($m$) represents a trade-off between hallucination suppression and general understanding capability. If $k$ is set too high, the orthogonal projection removes not only the counterfactual bias but also the critical semantic and grammatical features, damaging the model's performance. Conversely, if $k$ is too low, the core textual prior survives. A similar trade-off exists for $m$: setting it too high injects noisy visual artifacts that confuse the generation, while setting it too low fails to provide the kinematic anchor that is strong enough to overcome the language prior.

\subsection{The Necessity of Dual-Stream Rectification.}
We formulated ODR to simultaneously suppress the MLP output and inject into the Attention output, rather than relying on a single-stream intervention. Suppressing the MLP prior without Attention injection successfully prevents the model from relying on its textual prior, but leaves it without sufficient visual evidence to generate a correct counterfactual response. Conversely, injecting the Attention kinematics without suppressing the MLP forces the visual evidence to battle with an overpowering textual prior, which the MLP usually wins. The dual-stream approach is strictly necessary: the MLP suppression clears the semantic space, allowing the Attention injection to safely guide the residual stream toward the physically grounded truth.

\subsection{Impact of Toxic Prior Suppression on Architecturally Constrained Models.}
As shown in Table~\ref{tab:table_2}, LLaVA-NeXT-7B~\citep{llavanext} consistently exhibits the lowest baseline performance among standard video models, especially struggling with counterfactual temporal tasks. This devastating performance stems from the model's frame-concatenation architecture. LLaVA-NeXT lacks robust spatiotemporal inductive biases, thus it overly relies on static, semantic priors. Consequently, on counterfactual physics tasks, the model exhibits severe bias, hallucinating forward-time events and performing vastly worse than random chance. However, the application of \textsc{Vertex} yields a substantial absolute gain of 60.00 points on the Real-Reversed dataset. This extreme performance increase validates the efficacy of ODR. By explicitly suppressing the textual prior in the MLP layers and directly injecting kinematic vectors into the Attention, \textsc{Vertex} successfully overrides the model's hallucinations, forcing it to ground its understanding in actual temporal motion rather than static textual biases.

\begin{figure}[h]
    \begin{center}
    \includegraphics[width=\linewidth]{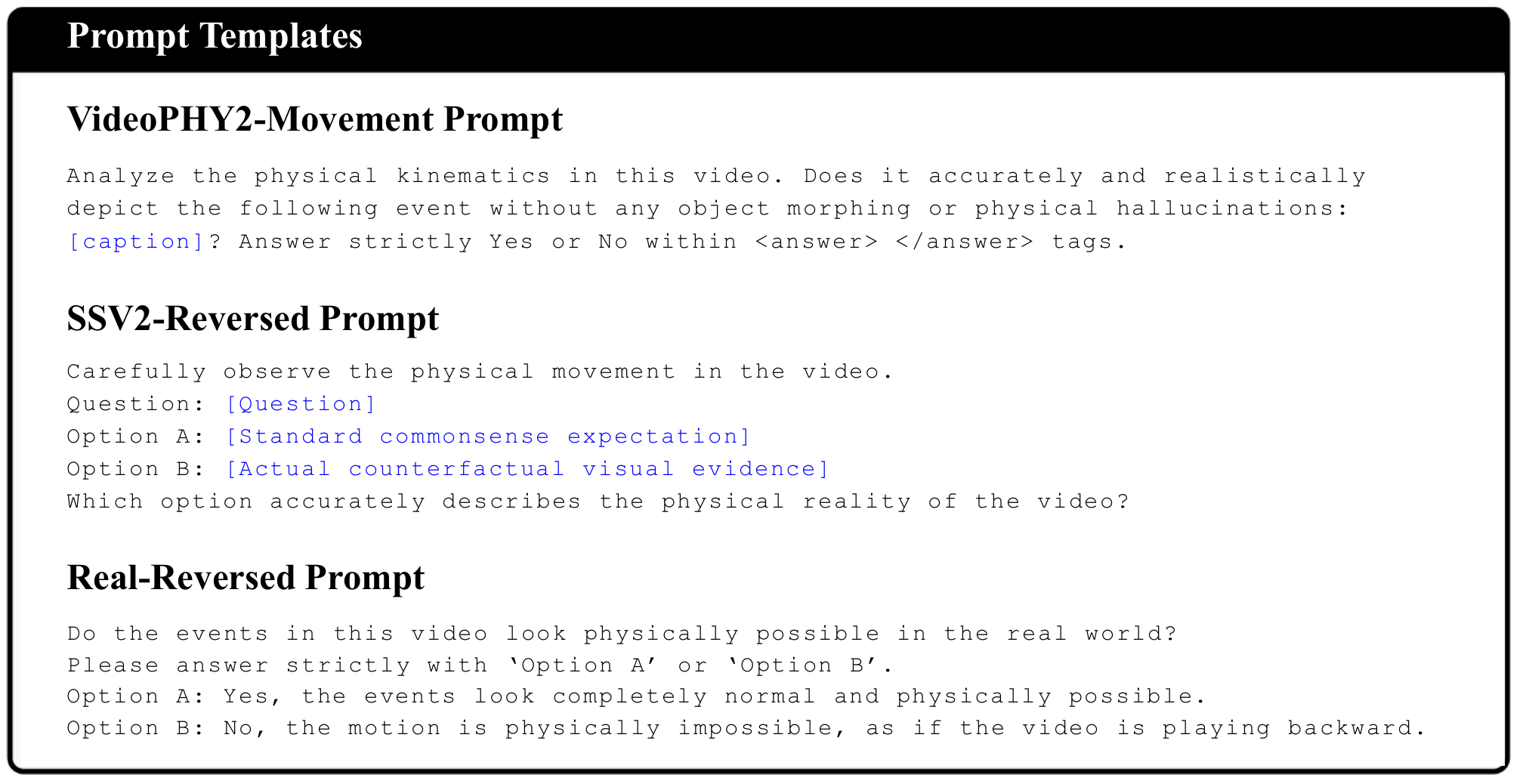}
    \end{center}
    \caption{Input prompts used for counterfactual physics datasets. \textcolor{blue}{Blue} text denotes input texts.}
    \label{fig:fig_7}
\end{figure}

\section{Datasets} 
\label{sec:appendix_e}

We conduct our evaluations across four targeted datasets. Each dataset is specifically curated to test physical commonsense, kinematic tracking, and temporal motion anomalies. We provide specific prompt templates for each dataset, and the dataset statistics are summarized in Table~\ref{tab:tab4}:

\begin{itemize}[leftmargin=16pt, itemsep=4pt, label=$\bullet$]

\item \textbf{VideoHallu-Physics:} A targeted subset extracted from the VideoHallu~\citep{videohallu} benchmark. To establish a baseline for the model's comprehension of natural physical dynamics, we strictly isolate and utilize videos exclusively from the ``Physics of Movement'' category. Structurally, each instance in this subset includes a short video paired with a specific question designed to check kinematic understanding, such as object trajectories, collisions, or physical state changes, alongside a ground-truth answer.

\item \textbf{VideoPHY2-Movement:} To further assess the physical grounding capabilities of multimodal Large Language Models, we utilize the VideoPHY2-Movement dataset, comprising 750 manually filtered videos of physical movements from the original VideoPHY2~\citep{videophy2} dataset. This dataset evaluates video understanding through a strict binary verification task using a unified prompt template, which is described in Figure~\ref{fig:fig_7}. This constrained verification format forces the model to directly cross-reference the textual assertion against the objective visual evidence, isolating its ability to accurately verify true physical dynamics without hallucinating or succumbing to parametric confirmation bias.

\item \textbf{SSV2-Reversed:} To evaluate the susceptibility of video models to temporal acausality, we construct the SSV2-Reversed benchmark by systematically filtering the Something-Something V2 (SSV2)~\citep{ssv2} dataset based on its ``original template'' annotations. Specifically, we isolate action categories representing irreversible physical processes, such as dropping an item or an object falling, where inverting the timeline explicitly yields counterfactual scenarios (e.g., a dropped object magically floating upwards). Through this targeted curation, we isolate 2,046 videos across eight directional physical interaction templates. As a preprocessing step, we temporally reverse the frame sequence of each video to generate these anomalous visual environments. To mitigate the autoregressive snowballing of parametric textual priors during evaluation, the dataset employs a constrained Multiple-Choice Question (MCQ) format using the unified prompt described in Figure~\ref{fig:fig_7}.

\item \textbf{Real-Reversed:} A custom dataset constructed from 50 real-world videos that are temporally reversed to create physically impossible motion and interactions. To directly probe the visual-knowledge conflict, we formulate the evaluation as a binary multiple-choice question-answering task. Models are asked whether the depicted events are physically possible in the real world, forcing them to choose between acknowledging the actual visual evidence or succumbing to their textual prior. To ensure systematic evaluation, all counterfactual question-answer pairs were generated using an advanced Large Language Model following a strict, unified prompt template described in Figure~\ref{fig:fig_7}.

\end{itemize}

\begin{table*}[h]
    \centering
    \caption{Statistics of datasets. For each dataset, we report the number of questions, number of videos, and video length statistics (in seconds).}
    \label{tab:tab4}
    \setlength{\tabcolsep}{7pt}
    \begin{tabular}{l l r r c c c c}
        \toprule
        Dataset & Category & Questions & Videos & Min (s) & Max (s) & Mean (s) & Std (s) \\
        \midrule
        \multirow{2}{*}{VideoHallu} 
        & Physics & 196 & 104 & 4.00 & 10.00 & 6.00 & 1.94 \\
        & Total   & 3233 & 549 & 4.00 & 10.00 & 5.84 & 1.70 \\
        \midrule
        \multirow{2}{*}{VideoPHY2}  
        & Movement& 750 & 750 & 3.20 & 6.12 & 4.73 & 0.91 \\
        & Total   & 3397 & 6800 & 3.20 & 6.12 & 4.55 & 0.99 \\
        \midrule
        \multirow{2}{*}{SSV2}
        & Reversed & 2046 & 2046 & 0.50 & 9.42 & 4.04 & 1.10 \\
        & Total   & 220847 & 220847 & 0.67 & 14.17 & 3.82 & 1.05 \\
        \midrule
        \multirow{1}{*}{Real Videos}
        & Total   & 50 & 50 & 1.00 & 3.20 & 2.95 & 0.39 \\
        \bottomrule
    \end{tabular}
\end{table*}

\section{Hyperparameter Tuning}
\label{sec:appendix_f}
The effectiveness of the Orthogonal Dual-stream Rectification (ODR) phase relies on the equilibrium of its push-pull mechanism. Because intervention magnitudes are highly sensitive to a model's specific parametric latent geometry, we independently tune and report the intervention hyperparameters for all models. 

The dual-stream intervention is controlled by two primary scalars:

\begin{itemize}[leftmargin=16pt, itemsep=4pt, label=$\bullet$]
    \item \textbf{Textual Suppression ({\small $\alpha$}):} Controls the intensity of subtracting the targeted textual prior from the MLP output. Excessive suppression ({\small $\alpha \ge 0.8$}) risks representation collapse, such as formatting loss and language drift, while insufficient suppression fails to overcome the parametric hallucination prior.
    \item \textbf{Kinematic Injection ({\small $\beta$}):} Determines the magnitude of the objective kinematic truth vector injected into the Attention residual stream. If this scalar is set too high, out-of-distribution visual evidence overwhelms the target layers; if set too low, the temporal tracking evidence remains diluted by the background tokens.
\end{itemize}

To identify the optimal architectural configuration, we conducted a systematic 2D grid search over {\small $\alpha \in \{0.2, 0.3, 0.4\}$} and {\small $\beta \in \{0.1, 0.3, 0.5\}$}. The grid demonstrates that \textsc{Vertex} maintains performance improvements across a continuous neighborhood of hyperparameters, confirming that the intervention relies on robust geometric alignment rather than isolated, brittle configurations.

\section{Further Analyses}
\label{sec:appendix_g}
We conducted further analyses across other evaluated benchmarks, as shown in Table~\ref{tab:table5},~\ref{tab:table6},~\ref{tab:table7}

While the full \textsc{Vertex} framework generally achieves optimal performance, results on the physical reasoning dataset VideoPHY2-Movement using Qwen3-Thinking reveal that both ``w/o OKA'' and the ``w/o TSE'' outperform the full zero-shot pipeline (Table~\ref{tab:table5}). We attribute this to the constructive nature of textual priors in Chain-of-Thought (CoT)~\citep{cot} architectures. Qwen3-Thinking uses its \texttt{<think>} phase to generate valid, step-by-step logic. For a physics-heavy dataset like VideoPHY2, these internal text representations are not just harmful biases, but they actively provide the physical rules required to understand the scene. Consequently, the full \textsc{Vertex} intervention can cause destructive interference by overly suppressing these crucial reasoning pathways. 

Our ablations demonstrate two effective mitigations for reasoning models. First, the ``w/o OKA'' ablation successfully grounds the Attention mechanism in visual evidence without starving the MLP of its valid logical priors. Alternatively, the Global TSE acts as a generalized low-pass filter, averaging subspaces across a calibration set to safely remove universal linguistic bias while leaving delicate instance-specific logic intact. This highlights that while normal Instance TSE remains the optimal strictly zero-shot baseline for standard VideoLLMs, intervention in CoT architectures requires either dynamic calibration of the suppression coefficient ({\small $\alpha$}) or the use of global subspaces to preserve representational freedom.

Despite the lower performance of the full framework, the complete \textsc{Vertex} pipeline still remains the superior systemic choice for general application. The ``w/o OKA'' ablation substitutes kinematic tracking with a dense mask, which also processes static background noise rather than isolating the true temporal motion necessary for robust physical grounding. Likewise, the ``w/o TSE'' ablation utilizes a Global subspace, which fundamentally breaks the strictly zero-shot nature of the framework by requiring prior access to an offline calibration dataset. Therefore, the full \textsc{Vertex} pipeline with kinematic OKA and instance-aware TSE offers the optimal theoretical and practical balance.

\begin{table}[h]
\centering
\small
\caption{Ablation studies of \textsc{Vertex} components on VideoPHY2-Movement.}
\label{tab:table5}
\setlength{\tabcolsep}{6.6pt}
\begin{tabular}{lccccc}
\toprule
\textbf{Configuration}
& OKA
& TSE
& ODR-$\alpha$
& ODR-$\beta$
& Acc. \\
\midrule

Baseline (Qwen3-VL-Thinking)
& -- & -- & $\times$ & $\times$ & 55.20 \\

\midrule
w/o OKA
& Dense & Instance & \checkmark & \checkmark & 65.60 \\

w/o TSE
& Kinematic & Global & \checkmark & \checkmark & \textbf{67.73} \\

w/o Suppression
& Kinematic & Instance & $\times$ & \checkmark & 61.47 \\

w/o Injection
& Kinematic & Instance & \checkmark & $\times$ & 62.40 \\

\rowcolor[HTML]{f1f3f5}
\textbf{\textsc{Vertex} (Full)}
& \textbf{Kinematic}
& \textbf{Instance}
& \checkmark
& \checkmark
& 63.47 \\

\specialrule{\heavyrulewidth}{0pt}{\belowrulesep}
\end{tabular}
\end{table}

\begin{table}[h]
\centering
\small
\caption{Ablation studies of \textsc{Vertex} components on SSV2-Reversed. \textbf{Bold} indicates the best result and \underline{underline} indicates the second best.}
\label{tab:table6}
\setlength{\tabcolsep}{10pt}
\begin{tabular}{lccccc}
\toprule
\textbf{Configuration}
& OKA
& TSE
& ODR-$\alpha$
& ODR-$\beta$
& Acc. \\
\midrule

Baseline (Video-R1)
& -- & -- & $\times$ & $\times$ & 5.72 \\

\midrule
w/o OKA
& Dense & Instance & \checkmark & \checkmark & 16.52 \\

w/o TSE
& Kinematic & Global & \checkmark & \checkmark & \textbf{18.82} \\

w/o Suppression
& Kinematic & Instance & $\times$ & \checkmark & 17.64 \\

w/o Injection
& Kinematic & Instance & \checkmark & $\times$ & 17.30 \\

\rowcolor[HTML]{f1f3f5}
\textbf{\textsc{Vertex} (Full)}
& \textbf{Kinematic}
& \textbf{Instance}
& \checkmark
& \checkmark
& \underline{18.62} \\

\specialrule{\heavyrulewidth}{0pt}{\belowrulesep}
\end{tabular}
\end{table}

\begin{table}[h]
\centering
\small
\caption{Ablation studies of \textsc{Vertex} components on Real-Reversed.}
\label{tab:table7}
\setlength{\tabcolsep}{5pt}
\begin{tabular}{lccccc}
\toprule
\textbf{Configuration}
& OKA
& TSE
& ODR-$\alpha$
& ODR-$\beta$
& Acc. \\
\midrule

Baseline (InternVL-3.5-8B-Thinking)
& -- & -- & $\times$ & $\times$ & 16.00 \\

\midrule
w/o OKA
& Dense & Instance & \checkmark & \checkmark & 8.00 \\

w/o TSE
& Kinematic & Global & \checkmark & \checkmark & 18.00 \\

w/o Suppression
& Kinematic & Instance & $\times$ & \checkmark & \textbf{20.00} \\

w/o Injection
& Kinematic & Instance & \checkmark & $\times$ & \textbf{20.00} \\

\rowcolor[HTML]{f1f3f5}
\textbf{\textsc{Vertex} (Full)}
& \textbf{Kinematic}
& \textbf{Instance}
& \checkmark
& \checkmark
& \textbf{20.00} \\

\specialrule{\heavyrulewidth}{0pt}{\belowrulesep}
\end{tabular}
\end{table}

\section{Analysis of Below-Chance Baselines on Counterfactual Reversal Benchmarks}
\label{sec:appendix_reversal}

On binary multiple-choice benchmarks such as SSV2-Reversed and Real-Reversed, unmodified VideoLLMs exhibit near-zero baseline performance (e.g., $5.72\%$ for Video-R1 and $0.24\%$ for LLaVA-NeXT-7B on SSV2-Reversed). To verify that these scores reflect vision-knowledge conflicts rather than parsing artifacts, we detail our answer-mapping protocol, option selection distributions, and per-category performance below.

\paragraph{Answer-Mapping Protocol and Parsing Integrity.}
As illustrated in Figure~7, each evaluation query pairs a temporally reversed video with two directional descriptions: \textbf{Option A} describes the canonical forward-time physical event (the linguistic prior, e.g., an object falling downward or liquid pouring into a container), whereas \textbf{Option B} describes the counterfactual time-reversed trajectory actually depicted in the video (the visual truth, e.g., an object rising upward into a hand). For standard instruction-tuned models (e.g., LLaVA-NeXT), we extract the selected option directly from the generated response. For Chain-of-Thought models (e.g., Video-R1), we parse the final answer emitted after the closing \texttt{</think>} delimiter and cross-check verbatim option phrases when stated in full. Across all $N = 2,046$ evaluation instances in SSV2-Reversed, $100.0\%$ of baseline generations map cleanly to either Option A or Option B ($0$ unparsed or malformed outputs), confirming that the low baseline scores are not caused by formatting mismatches.

\begin{table}[h]
\centering
\small
\caption{Option selection distribution on the \textbf{SSV2-Reversed} benchmark ($N = 2,046$). Unmodified models exhibit an extreme deterministic skew toward the forward-time textbook prior (Option A) with zero parsing failures.}
\label{tab:ssv2_option_dist}
\vspace{2mm}
\resizebox{\textwidth}{!}{%
\begin{tabular}{lccc}
\toprule
\textbf{Model Backbone} & \textbf{Option A: Forward Prior (Incorrect)} & \textbf{Option B: Visual Truth (Correct)} & \textbf{Unparsed / Invalid} \\
\midrule
Video-R1 & 1,929 (94.28\%) & 117 (5.72\%) & 0 (0.00\%) \\
LLaVA-NeXT-7B & 2,041 (99.76\%) & 5 (0.24\%) & 0 (0.00\%) \\
\bottomrule
\end{tabular}%
}
\end{table}

\paragraph{Option Selection Distribution.}
If the baseline models were confused by the prompt structure or guessing at random, predictions would split near $50\% / 50\%$. Instead, Table~\ref{tab:ssv2_option_dist} demonstrates a strong deterministic bias toward Option A. Unsteered Video-R1 selects the forward-time physical prior on $94.28\%$ of instances, while LLaVA-NeXT-7B selects it on $99.76\%$ of instances. In deep decoder layers ($l \ge L_{crit}$), parametric MLP projections overwrite the visual tokens in the residual stream, causing the model to output standard real-world physics over the reversed visual input. This failure mode is particularly pronounced in LLaVA-NeXT-7B, which processes video frames via spatial concatenation without explicit temporal trajectory grounding.

\begin{table}[h]
\centering
\small
\caption{Per-category baseline accuracy of \textbf{Video-R1} across the 8 physical action templates in \textbf{SSV2-Reversed} ($N = 2,046$).}
\label{tab:ssv2_per_class}
\vspace{2mm}
\begin{tabular}{lc}
\toprule
\textbf{SSV2-Reversed Action Category} & \textbf{Video-R1 Baseline Accuracy (\%)} \\
\midrule
Letting [something] roll down a slanted surface & 0.00 \\
Pouring [something] into [something] & 0.00 \\
Squeezing [something] & 0.00 \\
Tearing [something] into two pieces & 0.19 \\
Spinning [something] that quickly stops spinning & 0.39 \\
Pushing [something] so that it falls off the table & 12.45 \\
Dropping [something] into [something] & 19.66 \\
Throwing [something] in the air and letting it fall & 36.22 \\
\rowcolor[HTML]{D9E1F2}
\textbf{Overall (All Categories, $N = 2,046$)} & \textbf{5.72} \\
\specialrule{\heavyrulewidth}{0pt}{\belowrulesep}
\end{tabular}
\end{table}

\paragraph{Per-Category Accuracy Breakdown.}
Table~\ref{tab:ssv2_per_class} reports the baseline accuracy of Video-R1 across the 8 action templates comprising SSV2-Reversed. The prior bias is strongest on strictly unidirectional physical processes—such as gravity along an incline (\emph{rolling down a slanted surface}), fluid mechanics (\emph{pouring}), and irreversible material deformation (\emph{tearing})—where accuracy drops to $0.00\%\text{--}0.39\%$. Conversely, actions that naturally contain bidirectional vertical motion in forward time—such as \emph{``Throwing [something] in the air and letting it fall''}, which includes both an upward and downward arc—retain moderate baseline accuracy ($36.22\%$).

\section{Layer-wise Dynamics of Textual Prior Suppression}
\label{sec:appendix_h}
\begin{figure}[h]
    \begin{center}
    \includegraphics[width=\linewidth]{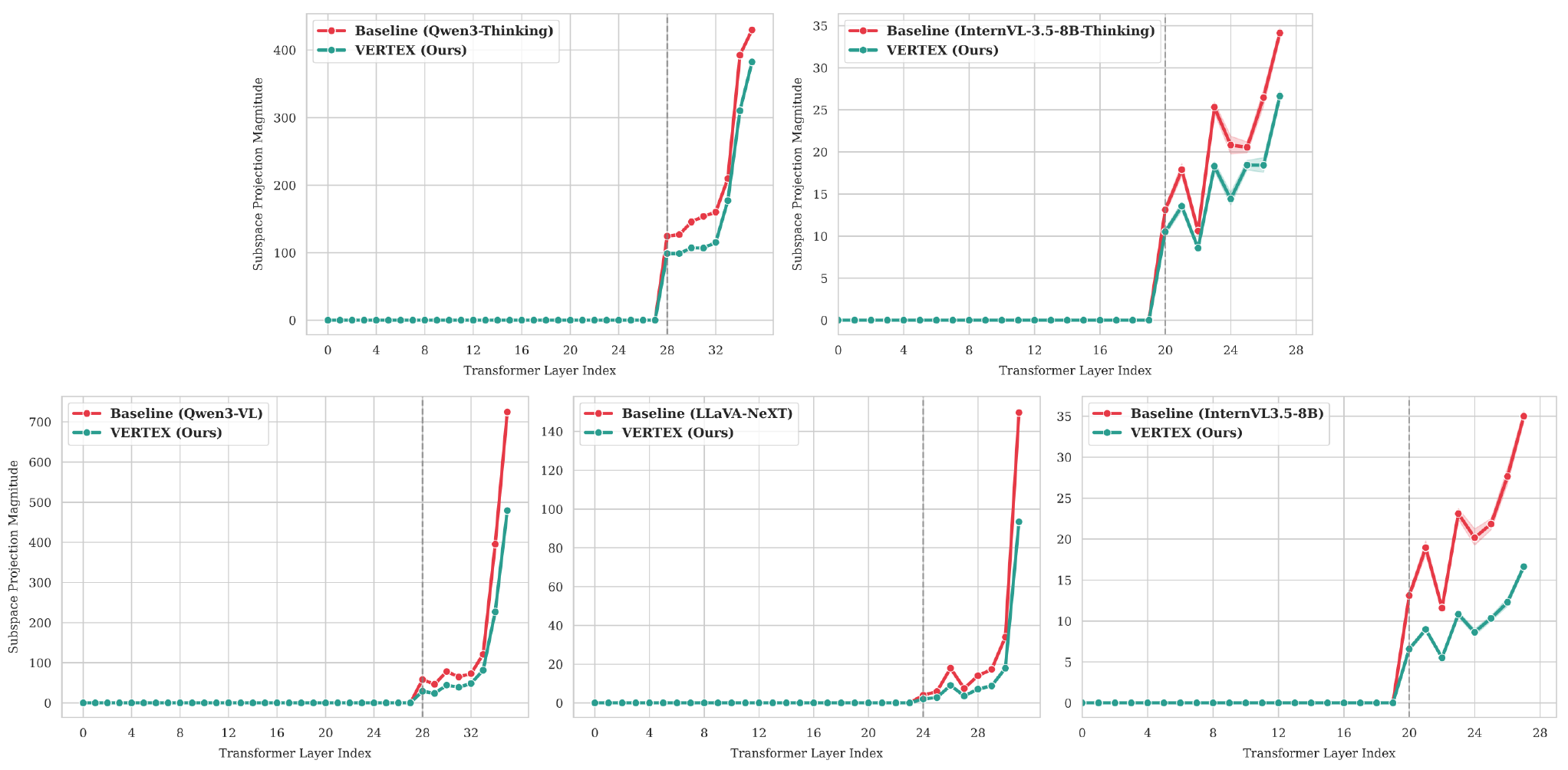}
    \end{center}
    \caption{Toxic Prior Alignment of baseline VideoLLMs (\red{$\bullet$}) and \textsc{Vertex} (\green{$\bullet$})}
    \label{figs:fig_8}
\end{figure}

We further conducted the Toxic prior alignment experiment we discussed in Section~\ref{sec:ablation} into other models. The resulting graphs are illustrated in Figure~\ref{figs:fig_8}. Consistent with our initial findings, all baseline VideoLLMs exhibit a sharp escalation in subspace projection magnitude within the deeper Transformer layers, indicating a over-reliance on parametric textual priors during late-stage decoding. However, the application of our framework successfully mitigates this issue. By intervening post-$L_{\mathrm{crit}}$ (denoted by the dashed vertical lines), \textsc{Vertex} consistently suppresses the magnitude of the toxic prior subspace, ensuring that visual evidence remains grounded through the final decoding layers.

\begin{figure}[t]
    \begin{center}
    \includegraphics[width=\linewidth]{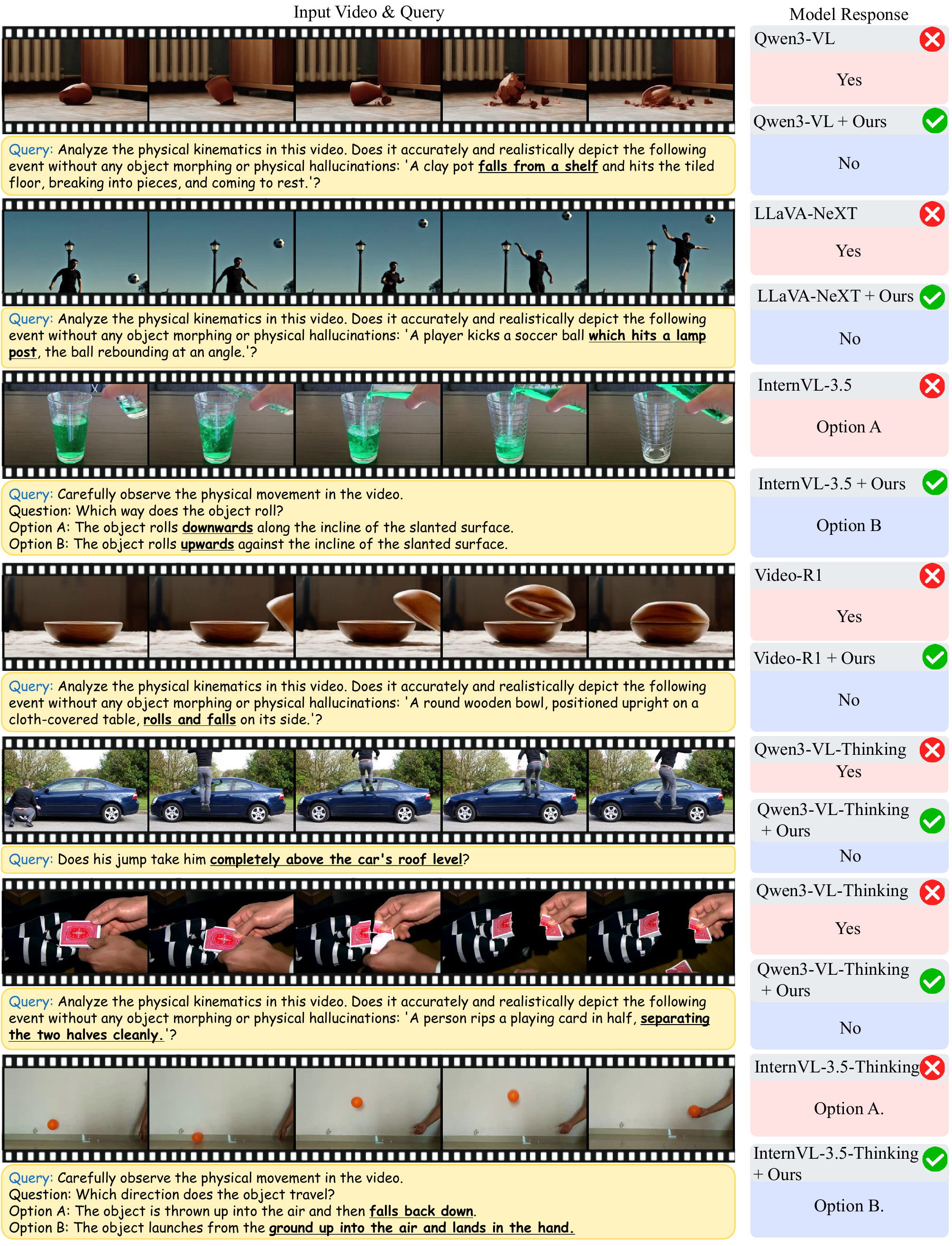}
    \end{center}
    \caption{Qualitative comparison of responses from the baseline model and \textsc{Vertex}.}
    \label{figs:fig_9}
\end{figure}

\section{Additional Qualitative Results}
\label{sec:appendix_i}
We provide further qualitative examples in Figure~\ref{figs:fig_9} to demonstrate the efficacy of \textsc{Vertex} across diverse video reasoning scenarios. Results show how the framework successfully mitigates severe vision-knowledge conflicts. In standard configurations, baseline models frequently hallucinate outcomes driven by pre-trained linguistic assumptions, completely overriding the visible kinematic evidence.

For instance, when given a video of an orange ball magically launching back into the hand, the baseline model incorrectly outputs Option A, saying that the events are physically possible, demonstrating a severe vision-knowledge conflict. Instead of relying on the actual reversed visual kinematics, the baseline defaults to its parametric textual prior, assuming standard forward-temporal physics of a ball bouncing to the ground. Conversely, \textsc{Vertex} successfully anchors the reasoning process to the true temporal motion and responds that the events are physically impossible (Option B), aligning perfectly with the ground-truth and yielding a contextually faithful prediction.

%% file: iclr2027_conference.bib
@article{qwen3,
  title={Qwen3 technical report},
  author={Yang, An and Li, Anfeng and Yang, Baosong and Zhang, Beichen and Hui, Binyuan and Zheng, Bo and Yu, Bowen and Gao, Chang and Huang, Chengen and Lv, Chenxu and others},
  journal={arXiv preprint arXiv:2505.09388},
  year={2025}
}

@article{llavavideo,
  title={Llava-video: Video instruction tuning with synthetic data},
  author={Zhang, Yuanhan and Wu, Jinming and Li, Wei and Li, Bo and Ma, Zejun and Liu, Ziwei and Li, Chunyuan},
  journal={arXiv preprint arXiv:2410.02713},
  year={2024}
}

@article{videor1,
  title={Video-r1: Reinforcing video reasoning in mllms},
  author={Feng, Kaituo and Gong, Kaixiong and Li, Bohao and Guo, Zonghao and Wang, Yibing and Peng, Tianshuo and Wu, Junfei and Zhang, Xiaoying and Wang, Benyou and Yue, Xiangyu},
  journal={Advances in Neural Information Processing Systems},
  volume={38},
  pages={99114--99137},
  year={2026}
}

@inproceedings{onethinker,
  title={Onethinker: All-in-one reasoning model for image and video},
  author={Feng, Kaituo and Zhang, Manyuan and Li, Hongyu and Fan, Kaixuan and Chen, Shuang and Jiang, Yilei and Zheng, Dian and Sun, Peiwen and Zhang, Yiyuan and Sun, Haoze and others},
  booktitle={Proceedings of the IEEE/CVF Conference on Computer Vision and Pattern Recognition},
  pages={5432--5443},
  year={2026}
}

@misc{ernie,
      title={ERNIE 4.5 Technical Report},
      author={Baidu ERNIE Team},
      year={2025},
      eprint={},
      archivePrefix={arXiv},
      primaryClass={cs.CL},
      url={}
}

@article{insight,
  title={Insight over sight: Exploring the vision-knowledge conflicts in multimodal LLMs},
  author={Liu, Xiaoyuan and Wang, Wenxuan and Yuan, Youliang and Huang, Jen-tse and Liu, Qiuzhi and He, Pinjia and Tu, Zhaopeng},
  journal={arXiv preprint arXiv:2410.08145},
  year={2024}
}

@inproceedings{seeing,
  title={When seeing overrides knowing: Disentangling knowledge conflicts in vision-language models},
  author={Ortu, Francesco and Jin, Zhijing and Doimo, Diego and Cazzaniga, Alberto},
  booktitle={Proceedings of the 64th Annual Meeting of the Association for Computational Linguistics (Volume 1: Long Papers)},
  pages={14109--14130},
  year={2026}
}

@article{sscd,
  title={Enhancing Video Representations with Spatiotemporal-Semantic Residual to Mitigate Hallucinations in Video Large Multimodal Models},
  author={Gao, Yuansheng and Zhao, Jinman and Zhang, Tong and Xu, Xingguo and Xing, Wenbin and Bao, Han and Wang, Zonghui and Chen, Wenzhi},
  journal={arXiv preprint arXiv:2601.22574},
  year={2026}
}

@article{stear,
  title={STEAR: Layer-Aware Spatiotemporal Evidence Intervention for Hallucination Mitigation in Video Large Language Models},
  author={Fan, Linfeng and Tian, Yuan and Li, Ziwei and Lu, Zhiwu},
  journal={arXiv preprint arXiv:2604.03045},
  year={2026}
}

@article{multitop,
  title={MultiToP: Learning to Patch Visual Tokens to Mitigate Hallucinations in Video Large Multimodal Models},
  author={Gao, Yuansheng and Xing, Wenbin and Yuan, Jiahao and Zhou, Kaiwen and Bao, Han and Wang, Zonghui and Chen, Wenzhi},
  journal={arXiv preprint arXiv:2606.11792},
  year={2026}
}

@inproceedings{mass,
  title={Mass: Motion-aware spatial-temporal grounding for physics reasoning and comprehension in vision-language models},
  author={Wu, Xiyang and Li, Zongxia and Jin, Jihui and KV, Gouthaman and Raj, Vishnu and Sinha, Nilotpal and Chen, Jingxi and Du, Fan and Manocha, Dinesh},
  booktitle={Proceedings of the IEEE/CVF Conference on Computer Vision and Pattern Recognition},
  pages={9433--9443},
  year={2026}
}

@article{system,
  title={From system 1 to system 2: A survey of reasoning large language models},
  author={Zhang, Duzhen and Li, Zhong-Zhi and Zhang, Ming-Liang and Zhang, Jiaxin and Liu, Zengyan and Yao, Yuxuan and Xu, Haotian and Zheng, Junhao and Chen, Xiuyi and Zhang, Yingying and others},
  journal={IEEE Transactions on Pattern Analysis and Machine Intelligence},
  year={2025},
  publisher={IEEE}
}

@article{cot,
  title={Chain-of-thought prompting elicits reasoning in large language models},
  author={Wei, Jason and Wang, Xuezhi and Schuurmans, Dale and Bosma, Maarten and Xia, Fei and Chi, Ed and Le, Quoc V and Zhou, Denny and others},
  journal={Advances in neural information processing systems},
  volume={35},
  pages={24824--24837},
  year={2022}
}

@article{testtime,
  title={Scaling llm test-time compute optimally can be more effective than scaling model parameters},
  author={Snell, Charlie and Lee, Jaehoon and Xu, Kelvin and Kumar, Aviral},
  journal={arXiv preprint arXiv:2408.03314},
  year={2024}
}

@inproceedings{mmmu,
  title={Mmmu: A massive multi-discipline multimodal understanding and reasoning benchmark for expert agi},
  author={Yue, Xiang and Ni, Yuansheng and Zhang, Kai and Zheng, Tianyu and Liu, Ruoqi and Zhang, Ge and Stevens, Samuel and Jiang, Dongfu and Ren, Weiming and Sun, Yuxuan and others},
  booktitle={Proceedings of the IEEE/CVF conference on computer vision and pattern recognition},
  pages={9556--9567},
  year={2024}
}

@inproceedings{mmbench,
  title={Mmbench: Is your multi-modal model an all-around player?},
  author={Liu, Yuan and Duan, Haodong and Zhang, Yuanhan and Li, Bo and Zhang, Songyang and Zhao, Wangbo and Yuan, Yike and Wang, Jiaqi and He, Conghui and Liu, Ziwei and others},
  booktitle={European conference on computer vision},
  pages={216--233},
  year={2024},
  organization={Springer}
}

@inproceedings{vcr,
  title={From recognition to cognition: Visual commonsense reasoning},
  author={Zellers, Rowan and Bisk, Yonatan and Farhadi, Ali and Choi, Yejin},
  booktitle={2019 IEEE/CVF Conference on Computer Vision and Pattern Recognition (CVPR)},
  pages={6713--6724},
  year={2019},
  organization={IEEE}
}

@inproceedings{videollava,
  title={Video-llava: Learning united visual representation by alignment before projection},
  author={Lin, Bin and Ye, Yang and Zhu, Bin and Cui, Jiaxi and Ning, Munan and Jin, Peng and Yuan, Li},
  booktitle={Proceedings of the 2024 conference on empirical methods in natural language processing},
  pages={5971--5984},
  year={2024}
}

@inproceedings{videogpt,
  title={Video-chatgpt: Towards detailed video understanding via large vision and language models},
  author={Maaz, Muhammad and Rasheed, Hanoona and Khan, Salman and Khan, Fahad},
  booktitle={Proceedings of the 62nd Annual Meeting of the Association for Computational Linguistics (Volume 1: Long Papers)},
  pages={12585--12602},
  year={2024}
}

@article{videohallu,
  title={Videohallu: Evaluating and mitigating multi-modal hallucinations on synthetic video understanding},
  author={Li, Zongxia and Wu, Xiyang and Shi, Guangyao and Qin, Yubin and Du, Hongyang and Zhou, Tianyi and Manocha, Dinesh and Boyd-Graber, Jordan},
  journal={Advances in Neural Information Processing Systems},
  volume={38},
  pages={76046--76078},
  year={2026}
}

@inproceedings{videophy2,
  title={Videophy-2: A challenging action-centric physical commonsense evaluation in video generation},
  author={Bansal, Hritik and Peng, Clark and Bitton, Yonatan and Goldenberg, Roman and Grover, Aditya and Chang, Kai-Wei},
  booktitle={International Conference on Learning Representations},
  volume={2026},
  pages={118456--118470},
  year={2026}
}

@inproceedings{quantiphy,
  title={Quantiphy: A quantitative benchmark evaluating physical reasoning abilities of vision-language models},
  author={Puyin, Li and Xiang, Tiange and Mao, Ella and Wei, Shirley and Chen, Xinye and Masood, Adnan and Fei-Fei, Li and Adeli, Ehsan},
  booktitle={Proceedings of the IEEE/CVF Conference on Computer Vision and Pattern Recognition},
  pages={33174--33184},
  year={2026}
}

@article{paibench,
  title={Pai-bench: A comprehensive benchmark for physical ai, 2025c},
  author={Zhou, Fengzhe and Huang, Jiannan and Li, Jialuo and Ramanan, Deva and Shi, Humphrey},
  journal={URL https://arxiv. org/abs/2512.01989},
  year={2025}
}

@article{internvl,
  title={Internvl3. 5: Advancing open-source multimodal models in versatility, reasoning, and efficiency},
  author={Wang, Weiyun and Gao, Zhangwei and Gu, Lixin and Pu, Hengjun and Cui, Long and Wei, Xingguang and Liu, Zhaoyang and Jing, Linglin and Ye, Shenglong and Shao, Jie and others},
  journal={arXiv preprint arXiv:2508.18265},
  year={2025}
}

@misc{llavanext,
    title={LLaVA-NeXT: Improved reasoning, OCR, and world knowledge},
    url={https://llava-vl.github.io/blog/2024-01-30-llava-next/},
    author={Liu, Haotian and Li, Chunyuan and Li, Yuheng and Li, Bo and Zhang, Yuanhan and Shen, Sheng and Lee, Yong Jae},
    month={January},
    year={2024}
}

@misc{logitlens,
    author       = {{nostalgebraist}},
    title        = {interpreting {{GPT:}}: the logit lens},
    howpublished = {LessWrong blog post},
    year         = {2020},
    month        = aug,
    url          = {https://www.lesswrong.com/posts/AcKRB8wDpdaN6v6ru/interpreting-gpt-the-logit-lens},
    note         = {Accessed: 2026-09-20}
}

@inproceedings{ssv2,
  title={The “something something” video database for learning and evaluating visual common sense},
  author={Goyal, Raghav and Kahou, Samira Ebrahimi and Michalski, Vincent and Materzynska, Joanna and Westphal, Susanne and Kim, Heuna and Haenel, Valentin and Fruend, Ingo and Yianilos, Peter and Mueller-Freitag, Moritz and others},
  booktitle={2017 IEEE international conference on computer vision (ICCV)},
  pages={5843--5851},
  year={2017},
  organization={IEEE}
}

@inproceedings{cotracker,
  title={Cotracker: It is better to track together},
  author={Karaev, Nikita and Rocco, Ignacio and Graham, Benjamin and Neverova, Natalia and Vedaldi, Andrea and Rupprecht, Christian},
  booktitle={European conference on computer vision},
  pages={18--35},
  year={2024},
  organization={Springer}
}

@inproceedings{tempcompass,
  title={Tempcompass: Do video llms really understand videos?},
  author={Liu, Yuanxin and Li, Shicheng and Liu, Yi and Wang, Yuxiang and Ren, Shuhuai and Li, Lei and Chen, Sishuo and Sun, Xu and Hou, Lu},
  booktitle={Findings of the Association for Computational Linguistics: ACL 2024},
  pages={8731--8772},
  year={2024}
}

@article{aotbench,
  title={Seeing the arrow of time in large multimodal models},
  author={Xue, Zihui Sherry and Luo, Romy and Grauman, Kristen},
  journal={Advances in Neural Information Processing Systems},
  volume={38},
  pages={90925--90955},
  year={2026}
}

@inproceedings{mitigate,
  title={Mitigating object hallucinations in large vision-language models through visual contrastive decoding},
  author={Leng, Sicong and Zhang, Hang and Chen, Guanzheng and Li, Xin and Lu, Shijian and Miao, Chunyan and Bing, Lidong},
  booktitle={2024 IEEE/CVF Conference on Computer Vision and Pattern Recognition (CVPR)},
  pages={13872--13882},
  year={2024},
  organization={IEEE}
}

@article{lanp,
  title={Lanp: Rethinking the impact of language priors in large vision-language models},
  author={Wu, Zongyu and Niu, Yuwei and Gao, Hongcheng and Lin, Minhua and Zhang, Zhiwei and Zhang, Zhifang and Shi, Qi and Wang, Yilong and Fu, Sike and Xu, Junjie and others},
  journal={arXiv preprint arXiv:2502.12359},
  year={2025}
}

@inproceedings{geva2021memories,
  title = {Transformer Feed-Forward Layers Are Key-Value Memories},
  author = {Geva, Mor and Schuster, Roei and Berant, Jonathan and Levy, Omer},
  booktitle = {Proceedings of the 2021 Conference on Empirical Methods in Natural Language Processing},
  year = {2021},
  publisher = {Association for Computational Linguistics},
  pages = {5484--5495},
  doi = {10.18653/v1/2021.emnlp-main.446},
  url = {https://aclanthology.org/2021.emnlp-main.446/}
}

@inproceedings{geva2022concepts,
  title = {Transformer Feed-Forward Layers Build Predictions by Promoting Concepts in the Vocabulary Space},
  author = {Geva, Mor and Caciularu, Avi and Wang, Kevin and Goldberg, Yoav},
  booktitle = {Proceedings of the 2022 Conference on Empirical Methods in Natural Language Processing},
  year = {2022},
  publisher = {Association for Computational Linguistics},
  pages = {30--45},
  doi = {10.18653/v1/2022.emnlp-main.3},
  url = {https://aclanthology.org/2022.emnlp-main.3/}
}

@inproceedings{meng2022rome,
  title = {Locating and Editing Factual Associations in {GPT}},
  author = {Kevin Meng and David Bau and Alex Andonian and Yonatan Belinkov},
  booktitle = {Advances in Neural Information Processing Systems},
  volume = {35},
  year = {2022},
  doi = {10.52202/068431-1262},
  url = {https://proceedings.neurips.cc/paper_files/paper/2022/hash/6f1d43d5a82a37e89b0665b33bf3a182-Abstract-Conference.html}
}

@inproceedings{li2026calrd,
  title = {{MLLMs} Get It Right, Then Get It Wrong: Tracing and Correcting Late-Layer Textual Bias},
  author = {Li, Xingming and Cheng, Ao and Sun, Qiyao and He, Xixiang and Ji, Xuanyu and Huang, Runke and Hu, Qingyong},
  booktitle = {Proceedings of the Thirty-Fifth International Joint Conference on Artificial Intelligence, {IJCAI-26}},
  publisher = {International Joint Conferences on Artificial Intelligence Organization},
  editor = {Diego Calvanese},
  pages = {1370--1378},
  year = {2026},
  month = {8},
  note = {Main Track},
  doi = {10.24963/ijcai.2026/153},
  url = {https://doi.org/10.24963/ijcai.2026/153}
}

@inproceedings{huang2023opera,
  title = {{OPERA}: Alleviating Hallucination in Multi-Modal Large Language Models via Over-Trust Penalty and Retrospection-Allocation},
  author = {Huang, Qidong and Dong, Xiaoyi and Zhang, Pan and Wang, Bin and He, Conghui and Wang, Jiaqi and Lin, Dahua and Zhang, Weiming and Yu, Nenghai},
  booktitle = {Proceedings of the IEEE/CVF Conference on Computer Vision and Pattern Recognition},
  pages = {13418--13427},
  year = {2024}
}

@inproceedings{li2023iti,
  title = {Inference-Time Intervention: Eliciting Truthful Answers from a Language Model},
  author = {Kenneth Li and Oam Patel and Fernanda Vi{\'e}gas and Hanspeter Pfister and Martin Wattenberg},
  booktitle = {Advances in Neural Information Processing Systems},
  volume = {36},
  year = {2023},
  doi = {10.52202/075280-1797},
  url = {https://proceedings.neurips.cc/paper_files/paper/2023/hash/81b8390039b7302c909cb769f8b6cd93-Abstract-Conference.html}
}

@inproceedings{liu2024vti,
  title = {Reducing Hallucinations in Large Vision-Language Models via Latent Space Steering},
  author = {Sheng Liu and Haotian Ye and James Y Zou},
  booktitle = {International Conference on Learning Representations},
  year = {2025},
  url = {https://proceedings.iclr.cc/paper_files/paper/2025/hash/b4008025c2182bfe16fcc8566ee14d64-Abstract-Conference.html}
}

@inproceedings{yang2025nullu,
  title = {Nullu: Mitigating Object Hallucinations in Large Vision-Language Models via {HalluSpace} Projection},
  author = {Yang, Le and Zheng, Ziwei and Chen, Boxu and Zhao, Zhengyu and Lin, Chenhao and Shen, Chao},
  booktitle = {Proceedings of the IEEE Conference on Computer Vision and Pattern Recognition},
  year = {2025}
}

@article{override,
  title={Vision-Default, Prior-Override: Causal Mechanisms of Perception-Knowledge Conflict in Vision-Language Models},
  author={Lietzow, Niclas and Bitterman, Danielle and Eickhoff, Carsten and Rudman, William and Golovanevsky, Michal},
  journal={arXiv preprint arXiv:2606.28273},
  year={2026}
}

@inproceedings{vcd,
  title={Mitigating object hallucinations in large vision-language models through visual contrastive decoding},
  author={Leng, Sicong and Zhang, Hang and Chen, Guanzheng and Li, Xin and Lu, Shijian and Miao, Chunyan and Bing, Lidong},
  booktitle={2024 IEEE/CVF Conference on Computer Vision and Pattern Recognition (CVPR)},
  pages={13872--13882},
  year={2024},
  organization={IEEE}
}

@article{tricd,
  title={Learning to decode against compositional hallucination in video multimodal large language models},
  author={Xing, Wenbin and Zha, Quanxing and Zu, Lizheng and Li, Mengran and Li, Ming and Yan, Junchi},
  journal={arXiv preprint arXiv:2602.00559},
  year={2026}
}
